\documentclass{article}
\usepackage[preprint]{cpal_2027}
\usepackage{graphicx}
\usepackage{amsmath,amssymb,mathtools,dsfont}
\usepackage{booktabs,longtable,array,calc}
\usepackage{placeins,xurl}
\usepackage[hidelinks]{hyperref}

\newcommand{\indicator}{\mathds{1}}
\makeatletter
\let\ifanonymousreview\if@submission
\makeatother
\ifanonymousreview
  \newcommand{\projectrepository}{[anonymous repository]}
\else
  \newcommand{\projectrepository}{\url{https://github.com/XuanjieLiu/ELPIS}}
\fi

\title{Emergence of Symbolic Proto-Language from Perception via Intrinsic Symmetry}
\author{%
  Xuanjie Liu\textsuperscript{1,\ensuremath{\dagger}},
  Yuxuan Wu\textsuperscript{1,\ensuremath{\dagger}},
  Ziyu Wang\textsuperscript{1,2},
  Gus Xia\textsuperscript{1,*}\\
  \textsuperscript{1}Mohamed bin Zayed University of Artificial Intelligence, Abu Dhabi, United Arab Emirates\\
  \textsuperscript{2}New York University, New York, NY, USA\\
  \textsuperscript{*}Corresponding author: \texttt{Gus.Xia@mbzuai.ac.ae}\\
  \textsuperscript{\ensuremath{\dagger}}These authors contributed equally to this work.
}

\begin{document}
\maketitle
\begin{abstract}
A central question in artificial intelligence and cognitive science is how language-like symbolic structure arises from perceptual experience. In this work, we show that discrete symbols and their contextual relations can emerge in neural networks when the self-supervised learning process is guided by intrinsic physical symmetry. Without predefined labels, our model trained only on grouped visual scenes can acquire a generalizable numerical structure that supports addition beyond its training experience and transfers across novel visual forms. The same mechanism also enables a model to discover pitches and scale relations from raw audio alone. Together, our findings identify intrinsic physical symmetry as a generative principle that organizes perception into generalizable symbolic structures.
\end{abstract}

\section{Introduction}\label{sec:introduction}

Symbolic language underpins rationality, science,
and human civilization, enabling us to think and coordinate far beyond
the limits of direct perception. Yet, a deep mystery, central to both
cognitive science and artificial intelligence (AI) remains: how can a language-like
symbolic structure emerge from raw perceptual experience
\cite{harnad1990symbol,hitzler2023roles}? Early AI systems were explicitly
symbolic yet perceptually blind; modern neural networks, in contrast,
perceive richly but lack self-generated symbolic structure
\cite{fodor1988connectionism}. Bridging the two---allowing
symbolic reasoning (System 2) to emerge autonomously from perception
(System 1)---would mark a major step toward understanding intelligence
itself \cite{marcus2003algebraic,taniguchi2018symbol,bengio2017consciousness}.

Among various symbolic constructs, natural numbers and addition form a
uniquely foundational core: numbers provide a vocabulary of discrete
symbols, while addition captures the relations among them. These symbols follow coherent addition relations, manifesting a basic prototype of language-like structures \cite{fodor1988connectionism}, which we refer to as \textit{symbolic proto-language}.
Children grasp numbers and addition intuitively \cite{gelman2009child,odic2018children}; formal mathematics builds on them
rigorously. In this article, we ask: can a learning system, exposed only
to some grouped visual scenes (e.g., one, two, three objects as shown in
Fig.~\ref{fig:main-1}A), spontaneously discover the concepts of number and addition without symbolic labels or counting supervision?

This problem can be decomposed into three linked challenges: (i) forming a vocabulary of symbols for natural numbers, (ii) learning relations among symbols, and (iii) generalizing those relations beyond direct experience. In machine learning, (i) can be naturally achieved with a discrete bottleneck in an autoencoder, and (ii) can be jointly learned by training a reasoning function over discrete representations to model their relations.
However, such learned relations alone do not guarantee coherent generalization to unobserved combinations (Fig. \ref{fig:main-1}A)---the reasoning function may fit to only seen visual groups without discovering a globally coherent symbolic structure.

We hypothesize that \textit{physical symmetry}---a modeling assumption that a rule (e.g., physical law) remains consistent under transformations of the system---is the key to achieving (iii). Conventional uses of physical symmetry in machine learning typically require such symmetry transformations to be specified in advance \cite{cohen2016group,kondor2018generalization,lecun-98h,liu2023learning}. For an emerging symbolic language, however, the relevant transformations should not be assumed a priori. This motivates an \textit{intrinsic} form of physical symmetry: symmetry transformations shall come from the model's own learned symbolic relations, and therefore, consistency is enforced between alternative computational paths of learned reasoning (see \hyperref[sec:results]{Results} for details).

Combining these three ingredients, we introduce \textbf{ELPIS}, a self-supervised framework for \textbf{E}mergent symbolic proto-\textbf{L}anguage from \textbf{P}erception via \textbf{I}ntrinsic \textbf{S}ymmetry. ELPIS forms discrete latent symbols from visual perception, learns relations among these symbols with reasoning functions, and imposes intrinsic physical symmetry to organize the learned relations into a coherent language. Without number labels, explicit arithmetic rules, or predefined transformation groups, ELPIS forms discrete representations that behave like natural numbers and support addition: \textit{when trained on only 30\% of possible visual groups, ELPIS generalizes to held-out addition queries with 96\% accuracy, whereas the same architecture without symmetry reaches only 16\%}.

This result is not merely an improvement in accuracy and sample efficiency. By shaping both symbolic representations and their relations toward coherent behaviors, ELPIS also exhibits \textbf{task-level generalizability}---we discover that the learned symbolic system exhibits properties of a meaningful numerical system by showing clear orderliness, supporting reasoning on fractional numbers (unseen during training), and better adaptation to subtraction. Moreover, the learned numerical proto-language can be aligned with more complex visual scenes through self-supervised grounding. Finally, to test whether intrinsic symmetry extends beyond numbers, we instantiate ELPIS in music, and discover that pitch-like symbols and scale relations can also emerge from raw audio with improved generalization to unseen keys.

Together, our findings suggest that intrinsic physical symmetry can provide a self-supervised route from perception to coherent symbolic proto-languages. More broadly, they position symmetry not merely as a constraint on learned representations, but as a generative principle for abstraction itself.

\phantomsection
\section{Results}\label{sec:results}

\subsection{The Emergence of Numbers and Addition}\label{the-emergence-of-numbers-and-addition}

Numbers and addition offer a foundational case of perceptually grounded symbolic organization: children infer them from grouped objects and extend them to new combinations \cite{wynn1992addition,barth2005abstract,starkey2014emergence,cheng2025kinds}. We use this case to test whether a self-supervised network, given only a subset of visual triplets and no symbolic labels or counting supervision, can form number-like symbols and apply their learned relation to unseen addition queries.

\begin{figure}[!htbp]
\centering
\includegraphics[width=0.83\textwidth]{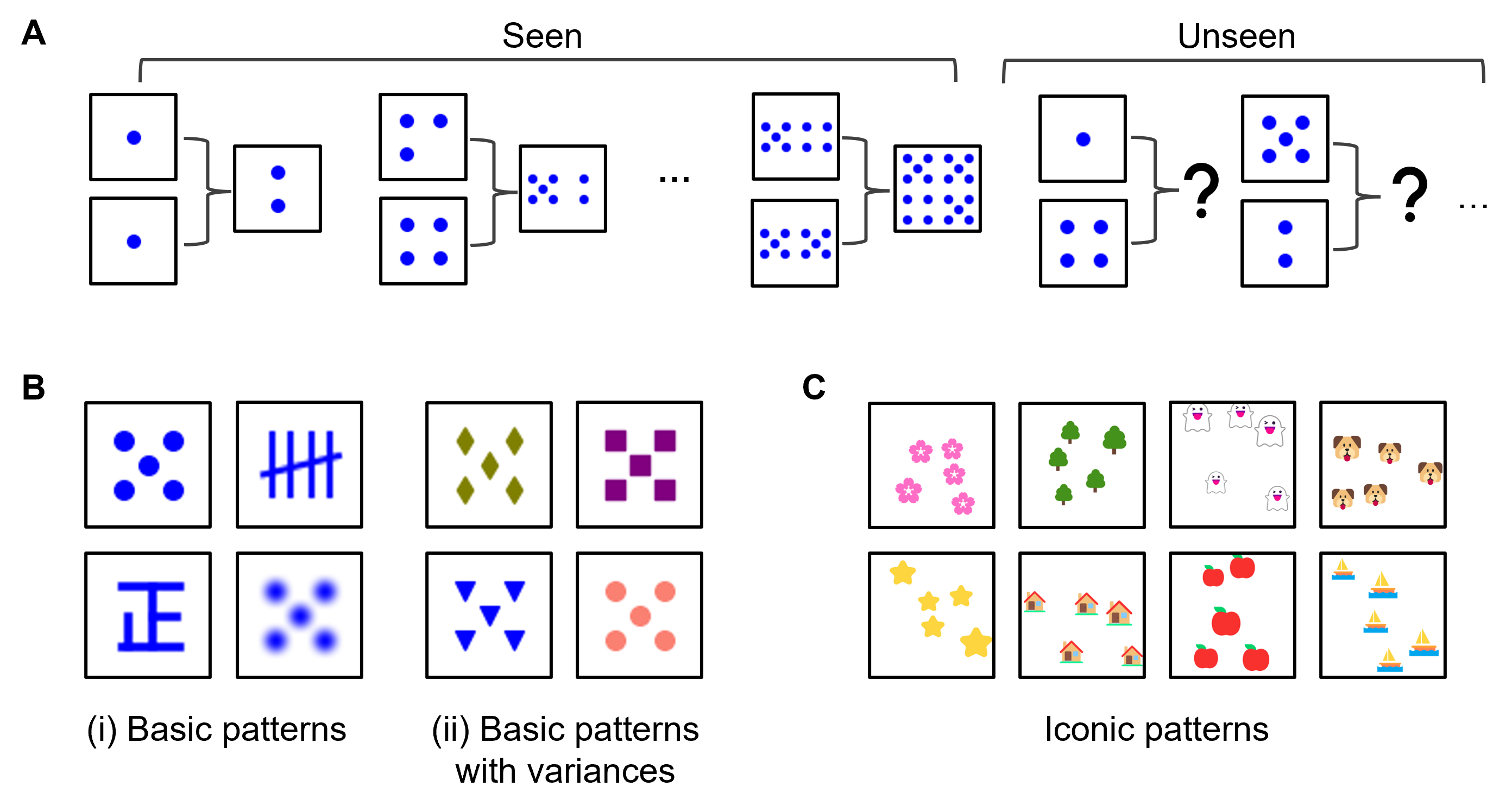}
\par\medskip
\includegraphics[width=0.83\textwidth]{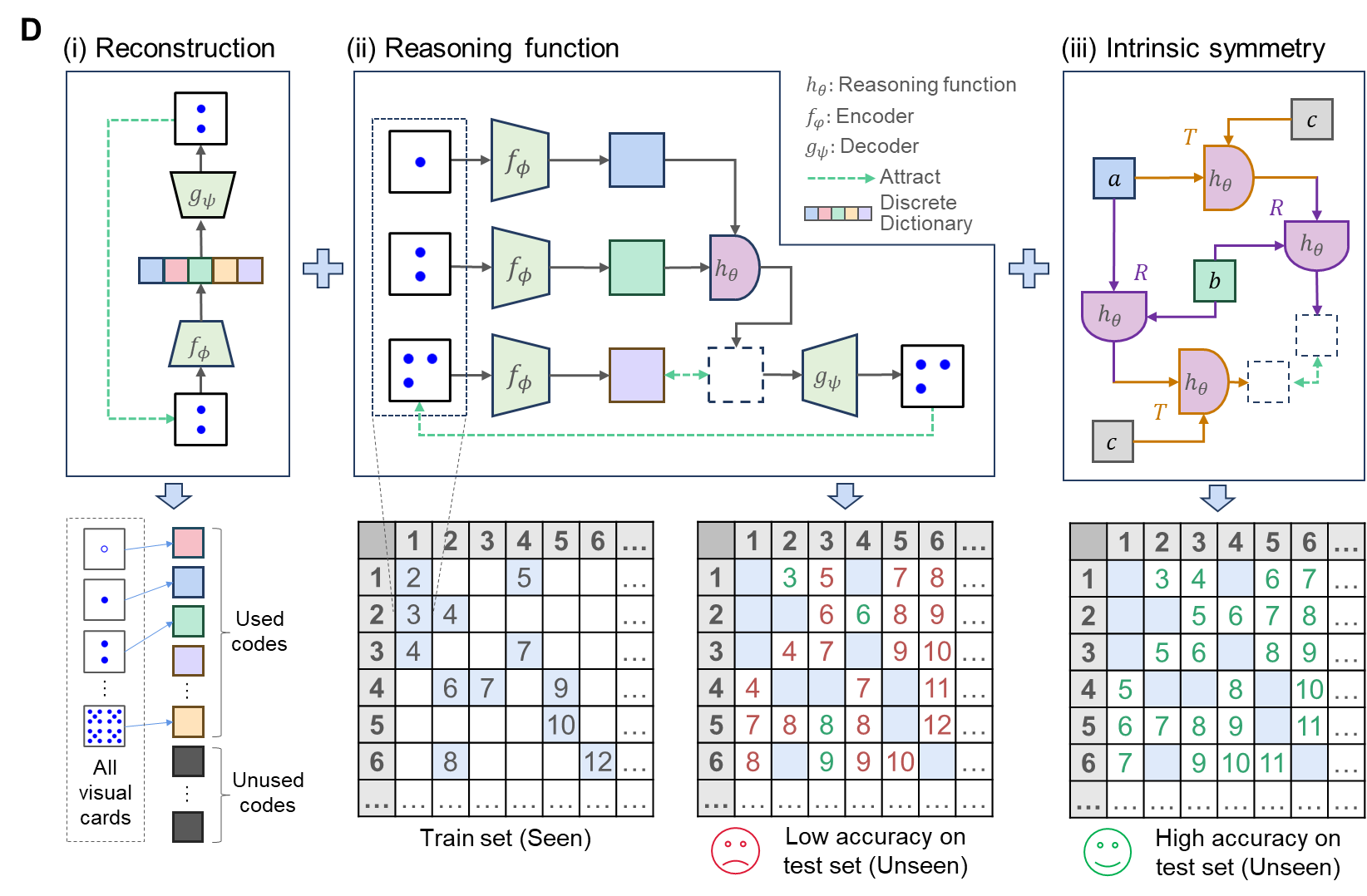}
\caption{\textbf{Architecture, data, and training pipeline of the ELPIS framework.} ~(\textbf{A}) Illustration of the dot-array dataset. Each example contains a triplet of images \(\text{(}x_{m},x_{n},x_{p}\text{)}\), with the relation of \(m + n = p\), where \(0\ \leq \ m,\ n,\ p\ \leq \ 20\). The model is trained on a subset of combinations (``Seen'') and evaluated on held-out combinations (``Unseen''). (\textbf{B}) Diverse perceptual inputs, including: (i) basic patterns---dot arrays, Western and Eastern tally marks, and blur variants; and (ii) style-variant patterns (with different shapes and colors). (\textbf{C}) More complex, iconic object patterns. For B and C, only patterns of five objects are shown here; other numbers follow a similar idea. (\textbf{D}) The ELPIS model and training objectives. The full system integrates three modules. (i) Reconstruction builds the vocabulary: a shared learnable dictionary yields 100 possible discrete codes, and a VQ-VAE encoder--decoder \(\text{(}f_{\phi},g_{\psi}\text{)}\) maps each perceptual input into a code and reconstructs it back to the image space. (ii) The reasoning function \(h_{\theta}\) learns the relations among symbols: a multilayer perceptron followed by a quantization layer, mapping the paired symbolic codes of\({\ x}_{m}\) and \(x_{n}\) to the symbolic code of \(x_{p}\). (iii) Intrinsic symmetry makes those relations generalize: \(h_{\theta}\) itself supplies both the law \(R\) and the transformation \(T\), so that the alternative computational paths \(T\left( R( \cdot ) \right)\) and \(R\left( T( \cdot ) \right)\) are constrained to agree, with no transformation group specified in advance. The bottom grids highlight that with only modules (i) and (ii), the model learns to perform addition but does not generalize to Unseen, while incorporating (iii) as a fundamental inductive bias enables near-perfect generalization.}
\label{fig:main-1}
\end{figure}

We construct three visual settings, progressively
introducing more challenges in abstracting numbers from visual
appearances: 1) dot arrays (Fig.~\ref{fig:main-1}A), where each image triplet represents two addends and their sum, 2) more patterns with diverse
colors, blur, or shapes (Fig.~\ref{fig:main-1}B), and 3) realistic icons with random
positions and sizes (Fig.~\ref{fig:main-1}C). In this section, we focus on the results
of version 1: learning a symbolic proto-language from dot arrays. We provide
results for version 2 in Supplementary Section~S.1.4, which yield
very similar findings. We will also show that models trained on version
1 can be adapted to version 3 to recognize realistic patterns in the
next section.

ELPIS addresses the three requirements for a symbolic proto-language---a discrete vocabulary, learned relations among symbols, and generalization of relations---with three linked modules. First, a vector-quantized variational autoencoder (VQ-VAE) maps
each input image to a discrete latent code from a fixed-size learned
dictionary (Fig.~\ref{fig:main-1}D-i) \cite{van2017neural}. This
learned dictionary provides the basis for symbol formation: each
perceptual input is compressed into a single discrete code, yielding a
set of reusable symbolic units. These codes remain semantically unstructured if no constraints are imposed on their relations. Second, a neural reasoning function takes the symbolic codes
corresponding to two inputs and predicts the code of their sum
(Fig.~\ref{fig:main-1}D-ii). In this way, the model learns relations among symbols from observed data, but its generalization remains
limited, as it tends to memorize relations encountered during training.
Finally, intrinsic physical symmetry (Fig.~\ref{fig:main-1}D-iii) is enforced on latent representations and the reasoning function. We now introduce this principle and show that it enables generalization to unseen addition queries.

Physical symmetry is characterized by a transformation \(T\) and a law
\(R\) that commute, i.e., \(T(R( \cdot )) = R(T( \cdot ))\). A classic
example is that Newtonian dynamics are invariant under Galilean
transformations. In machine learning, we reinterpret this principle in
latent space: \(R\) corresponds to a learned reasoning function over
symbolic codes, while \(T\) represents a transformation within the same
latent space.
Prior work typically assumes known transformation groups for \(T\), such as
translations or rotations, to learn representations with prescribed
equivariance, invariance, or other desired properties \cite{liu2023learning}.
ELPIS instead asks how a relational symbolic system itself can emerge from data, and therefore stipulates no domain-specific transformation in advance. Both \(R\) and \(T\) are
parameterized operations within the symbolic system, making this physical symmetry constraint intrinsic: alternative computational paths of reasoning and transformation should agree. The benefit of intrinsic physical symmetry is twofold. First, it improves sample efficiency by augmenting training signals at the representation level. Second, it jointly shapes
the reasoning module and discrete representations towards generalizability: the former must
extend coherently to unseen combinations, while the latter is simultaneously regularized to support this extension.

For numerical addition, we construct \(T\) and \(R\) from the same reasoning function \(h_{\theta}\) with different context conditions. For symbols \(a\), \(b\), and \(c\), we define \(R_b(a)=h_{\theta}(a,b)\) and \(T_c(a)=h_{\theta}(a,c)\).
The symmetry condition \(T_c(R_b(a))=R_b(T_c(a))\) becomes
\(h_{\theta}(h_{\theta}(a,b),c)=h_{\theta}(h_{\theta}(a,c),b)\). ELPIS does \textit{not} assume that the reasoning function itself is commutative (\(h_{\theta}(a,b)\) is not necessarily equal to \(h_{\theta}(b,a)\)); during implementation, both \(T\) and \(R\) may have two parameterizations according to the order of addends. The complete formulation is given in Methods, with alternative formulations and ablations in Supplementary Section~S.1.5.

\begin{figure}[!htbp]
\centering
\includegraphics[width=0.75\textwidth]{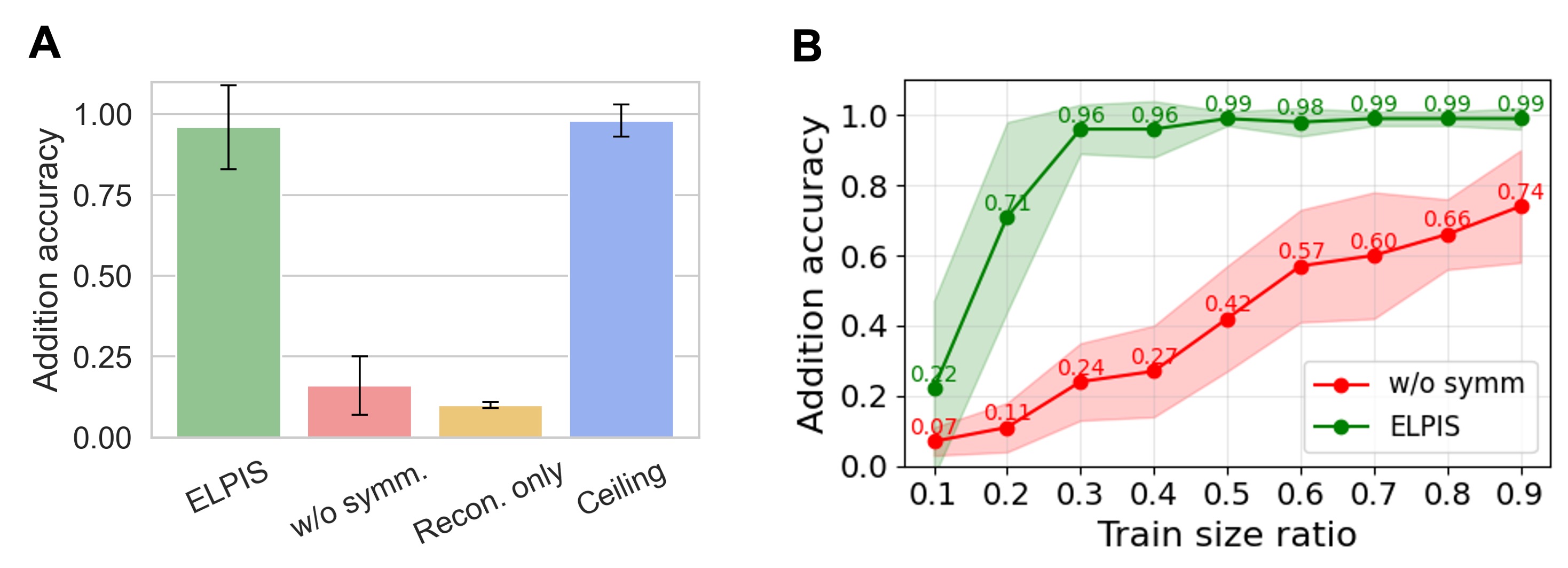}
\par\medskip
\includegraphics[width=0.75\textwidth]{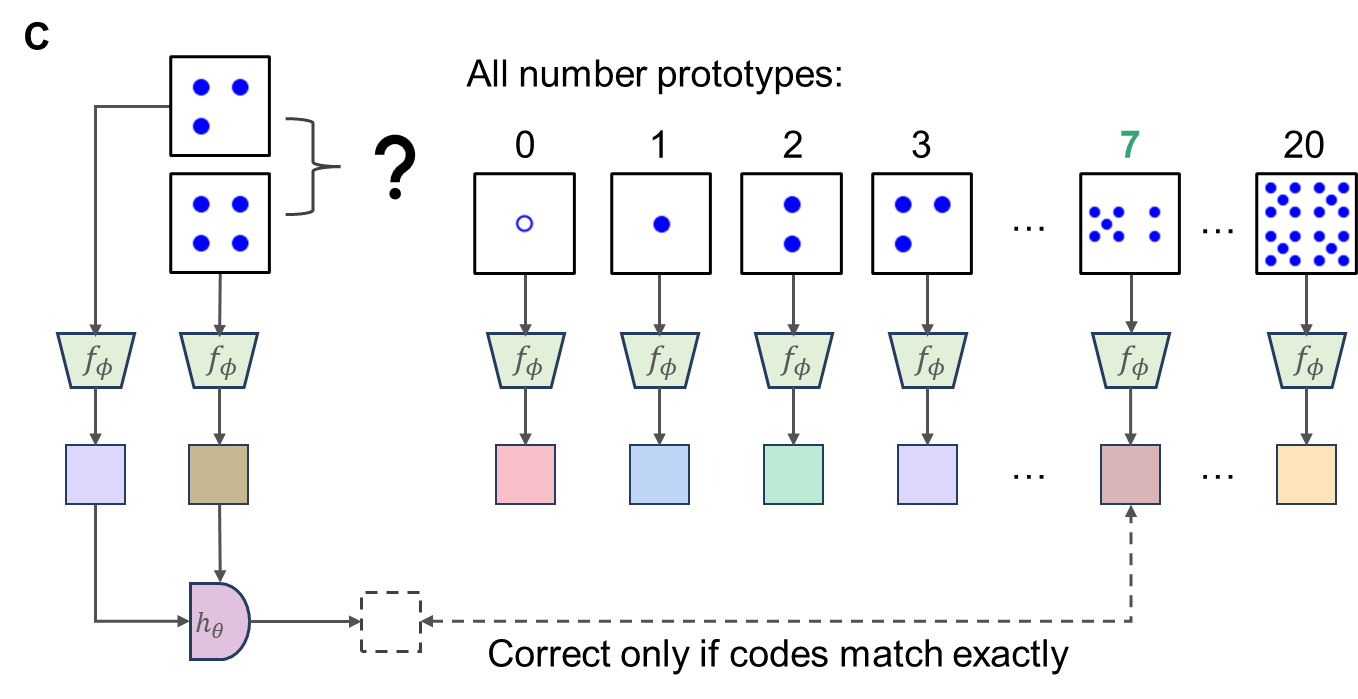}
\caption{\textbf{The evaluation of the learned symbolic language: generalizability of ``addition'' (reasoning) on unseen questions.} (\textbf{A}) A comparison of addition accuracy on unseen addend pairs between ELPIS and alternative models, all trained on the same fixed split of 68 of 231 ordered pairs (\({\sim}30\%\)). The alternatives are: \emph{w/o symm.}, the same architecture and losses with the intrinsic-symmetry term removed; \emph{Recon. only}, a VQ-VAE trained only for reconstruction and evaluated with a randomly initialized, untrained reasoning function; and \emph{Ceiling}, the \emph{w/o symm.} model trained on all ordered addend pairs and therefore evaluated on relations it has already seen, serving as an upper reference rather than a generalization result. (\textbf{B}) Addition accuracy as a function of training-data ratio, with the train--test split resampled for every run, comparing ELPIS with the model without symmetry: ELPIS rapidly achieves near-perfect accuracy with a small fraction of training pairs, whereas the w/o symmetry model improves gradually with increasing data, revealing a pronounced gap in sample efficiency and generalization. \textbf{(C)} Schematic illustration of the hard-matching criterion used in A and B. For each query \(\text{(}x_{m},x_{n}\text{)}\), the predicted symbolic code for the sum is regarded as correct only if it matches the exact code encoded from the true sum image. Bars in A and lines in B show the mean over \(n=20\) independent runs; error bars and shaded bands denote s.d.}
\label{fig:main-2}
\end{figure}

The main evaluation focuses on whether the symbolic structure learned by
ELPIS can \emph{generalize} to unseen addition problems when trained
only on a subset of image triplets. The addition accuracy is computed
using the \textbf{Hard Matching} criterion, which requires the reasoning
result to match the exact code of the correct sum. (A complementary
distance-based criterion is described in Supplementary
Section~S.1.2.1, with results in Supplementary Section~S.1.3 that yield
a very similar pattern.) A highlighted result is shown in
Fig.~\ref{fig:main-2}A: trained on only \(30\%\) addend pairs, ELPIS achieves around
\(96\%\) accuracy (green bar) on the held-out test set, approaching the
performance ceiling under full-data training (blue bar). In contrast,
removing intrinsic symmetry (w/o symm.) leads to a dramatic performance
degradation, with accuracies of \(16\%\). Training only the VQ-VAE for
reconstruction (Recon. only) and using a randomly initialized, untrained
reasoning function at test time yields near chance-level performance. We further examine generalization capability as a function
of training set size (Fig.~\ref{fig:main-2}B). ELPIS reaches near-perfect accuracy with
less data and saturates rapidly. By contrast, without intrinsic
symmetry, generalization improves only gradually as more data is added,
remaining far from saturation even when \(90\%\) of addend pairs are
observed.
Together, these results demonstrate the strong ability of
ELPIS to perform unseen addition problems, suggesting that intrinsic
symmetry enables generalization beyond limited experience or mere
memorization \cite{lake2018generalization}. Furthermore, ELPIS shows the same performance gain over the no-symmetry model on patterns with more diverse colors, blur, or shapes (Supplementary Section~S.1.4), showing that the resulting advantage is not limited to deterministic templates.

\begin{figure}[!htbp]
\centering
\includegraphics[width=0.96\textwidth]{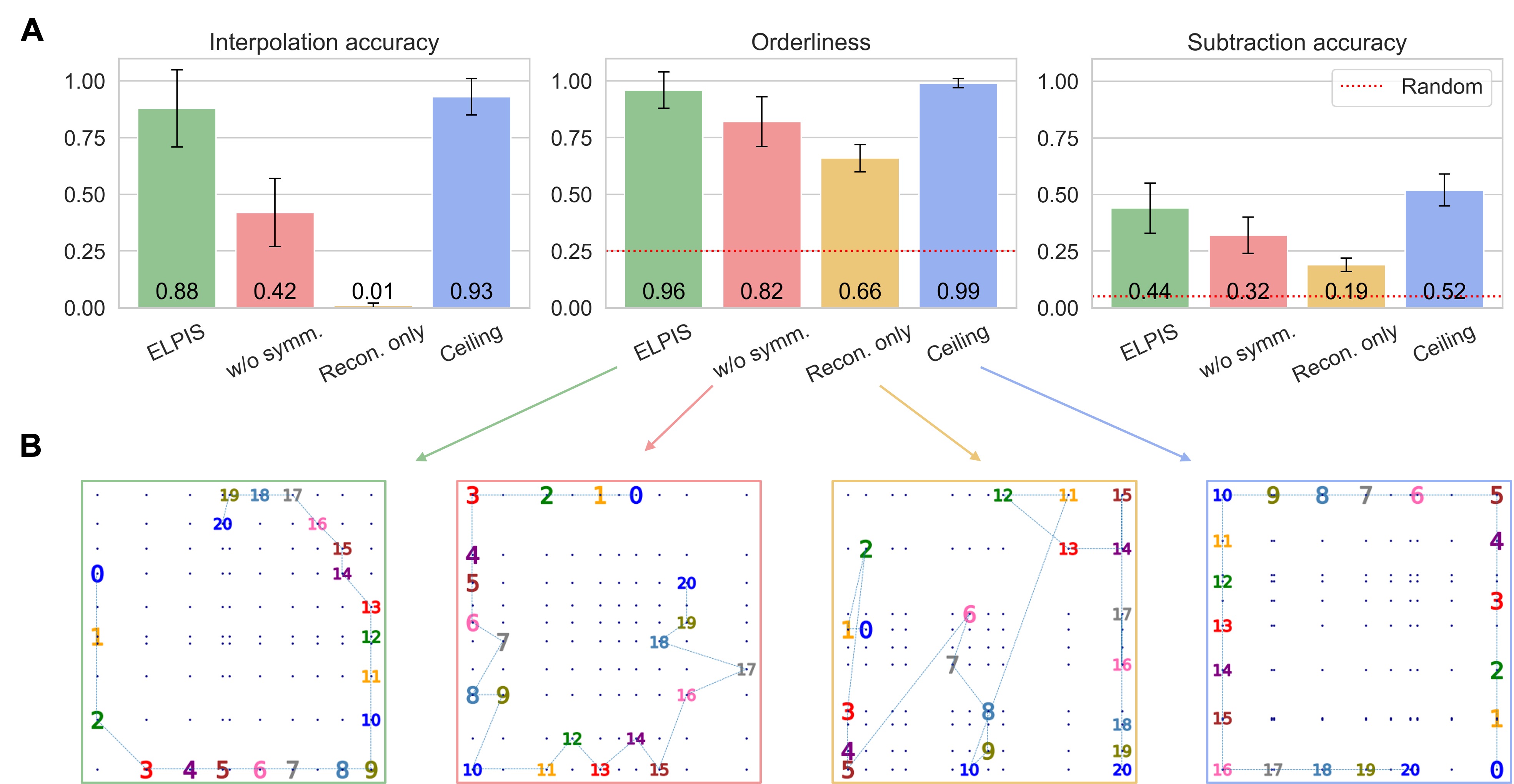}
\par\medskip
\includegraphics[width=0.96\textwidth]{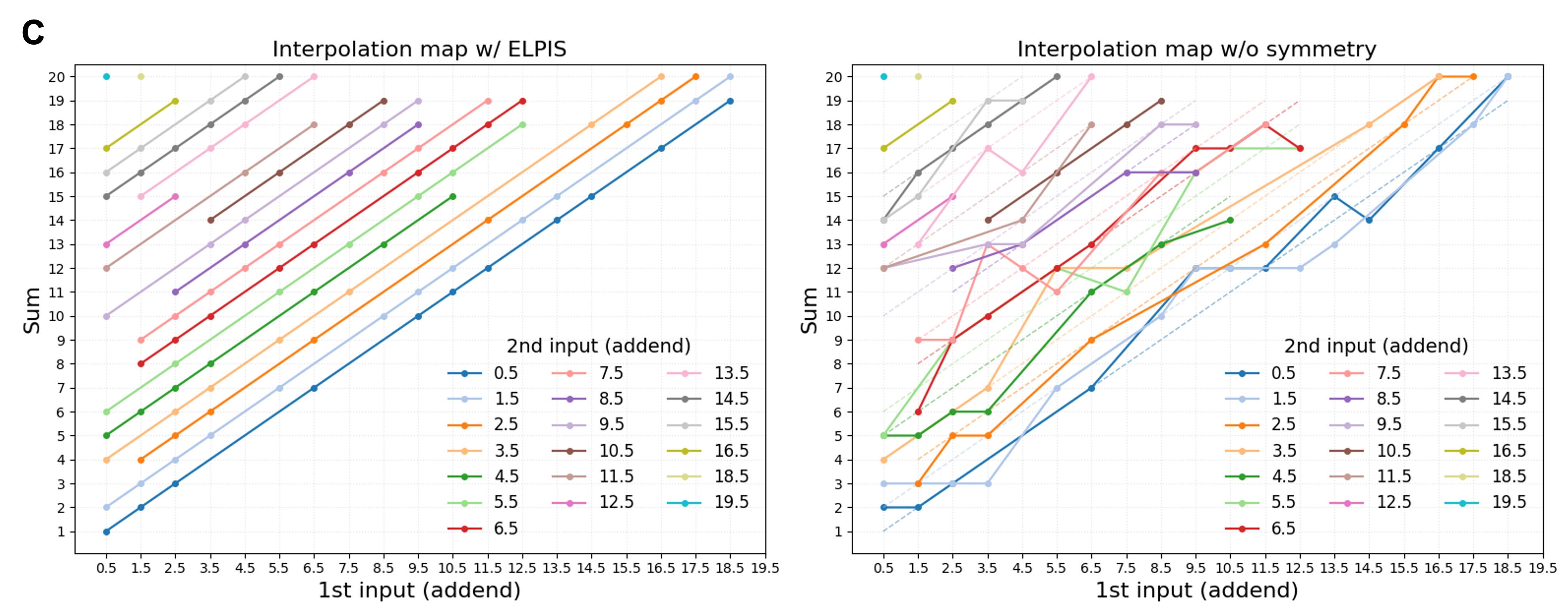}
\caption{\textbf{Emergent structural properties of the representation spaces (of symbolic natural numbers) learned by different models.} (\textbf{A}) Overall analysis results of different models on three metrics: 1) \textbf{interpolation accuracy}, measuring whether the learned integer representation and addition can generalize to fractional numbers; 2) \textbf{orderliness}, measuring how orderly the learned symbolic representations are arranged according to their numerical semantics, with an ideal score of 1.0; and 3) \textbf{subtraction accuracy}, evaluating how well the learned symbolic representations from addition are reusable in subtraction. None of these properties is optimized for during training. Red dotted lines in the orderliness and subtraction panels mark the random baseline, evaluated on symbolic representations randomly arranged in the latent space. Error bars denote s.d. over 20 independent runs. (\textbf{B}) A 2D visualization of the latent spaces learned by different models: small dots are all available codes in the dictionary, and colored numerals mark the codes occupied by each number concept from 0 to 20, connected in numerical order. The symbols learned by ELPIS are arranged in a more orderly manner (i.e., with high ``orderliness''), closer to the ideal (ceiling) scenario, whereas the alternatives show noticeable local violations. \textbf{(C)} Detailed interpolation maps for ELPIS (left) and for the model without symmetry (right), highlighting that ELPIS achieves semantically coherent, near-perfect interpolation accuracy, a property lost when symmetry is missing. The x-axis denotes one interpolated addend, and the colored lines denote the other addends. The y-axis shows the predicted sum. In this case, we only tested whether \(n.5\ + \ m.5\) matches \(m + n + 1\), where the latent code of \(x.5\) is obtained by interpolating the codes of \(x\) and \(x + 1\). To make a fair comparison, we create interpolation cases only adjacent to training pairs (e.g., we test \(3.5 + 5.5 = 9\) only if \(3 + 6\) or \(4 + 5\) appears in the training set). For panels A--C, all models except the ceiling are trained on the same \(30\%\) subset as in Fig.~\ref{fig:main-2}A; the ceiling model uses the no-symmetry objective but is trained on all addend pairs.}
\label{fig:main-3}
\end{figure}

Besides strong generalizability in the addition task, we find that the
symbolic representation learned by ELPIS exhibits \emph{structural properties}
characteristic of natural numbers. These properties are evaluated along three dimensions: interpolation between adjacent integer codes, local orderliness in the latent space, and transfer of the learned representations to subtraction (Fig.~\ref{fig:main-3}). Importantly, none of these properties are explicitly supervised during previous training; they emerge spontaneously from the learned representations.

Interpolation analysis reveals that the latent space encodes meaningful
semantics beyond integers. Although the model is trained only on
integers, it supports coherent reasoning over intermediate values.
Concretely, we construct interpolated symbols by taking midpoints
between adjacent integers (e.g., between \(3\) and \(4\) to form a
midpoint code for \(3.5\); see Methods), and query the learned reasoning
function on these simple fractional inputs. Fig.~\ref{fig:main-3}A shows that ELPIS
achieves high interpolation accuracy (\(88\%\)), substantially
outperforming the model trained without symmetry (\(42\%\)) and the
reconstruction-only baseline (\(1\%\)), approaching the ceiling
(\(93\%\)). This advantage is illustrated qualitatively in Fig.~\ref{fig:main-3}C, where the
x-axis denotes one interpolated addend, the colored lines correspond to
the other addend, and the y-axis shows the predicted sum: ELPIS exhibits
near-linear trajectories consistent with the arithmetic structure,
whereas removing symmetry produces distorted interpolation behavior.

Symmetry also induces a highly ordered latent structure resembling a
mental number representation \cite{dehaene1993mental,liu2025large}, as shown in Fig.~\ref{fig:main-3}B. The
background plane visualizes the learned latent space, where each point
corresponds to a discrete code and distances reflect latent similarity.
\textbf{Orderliness} is quantified by whether adjacent integers are
embedded proximally, with an ideal score of \(1.0\) (see Methods). As
summarized in Fig.~\ref{fig:main-3}A, ELPIS achieves higher orderliness (\(0.96\)),
better than the model without symmetry (\(0.82\)) or with
reconstruction only (\(0.66\)), and close to the ceiling (\(0.99\)).
Fig.~\ref{fig:main-3}B provides a representative visualization: ELPIS organizes symbols into
a near-monotonic arrangement close to the ideal (ceiling) scenario,
while alternative models exhibit noticeable local violations.

Finally, we evaluate whether the learned symbols support reuse beyond
the training task (see Methods; additional repeated-run details are
provided in Supplementary Section~S.1.3). We freeze the encoder and symbolic
codes and train a new reasoning module for the subtraction task with
limited supervision. Fig.~\ref{fig:main-3}A shows that representations learned by ELPIS
achieve substantially higher subtraction accuracy (\(44\%\)) than those
learned without symmetry (\(32\%\)) or with reconstruction only
(\(19\%\)), consistently exceeding a random baseline and approaching the
ceiling (\(52\%\)).~

Together, these results indicate that intrinsic physical symmetry not
only improves generalizability for the addition task, but also induces a well-structured representational space of numbers from limited training samples, manifesting coherent
interpolation, ordered geometry, and even transferable algebraic
utility.

\subsection{Generalizing to Complex Visual
Scenes}\label{generalizing-to-complex-visual-scenes}

One may ask whether abstract number concepts learned from simple
patterns can generalize to more complex visual scenes also without
relying on number labels. If so, the model would be able to perform
counting in more realistic scenarios in a fully self-supervised
manner.~

\begin{figure}[!htbp]
\centering
\includegraphics[width=0.96\textwidth]{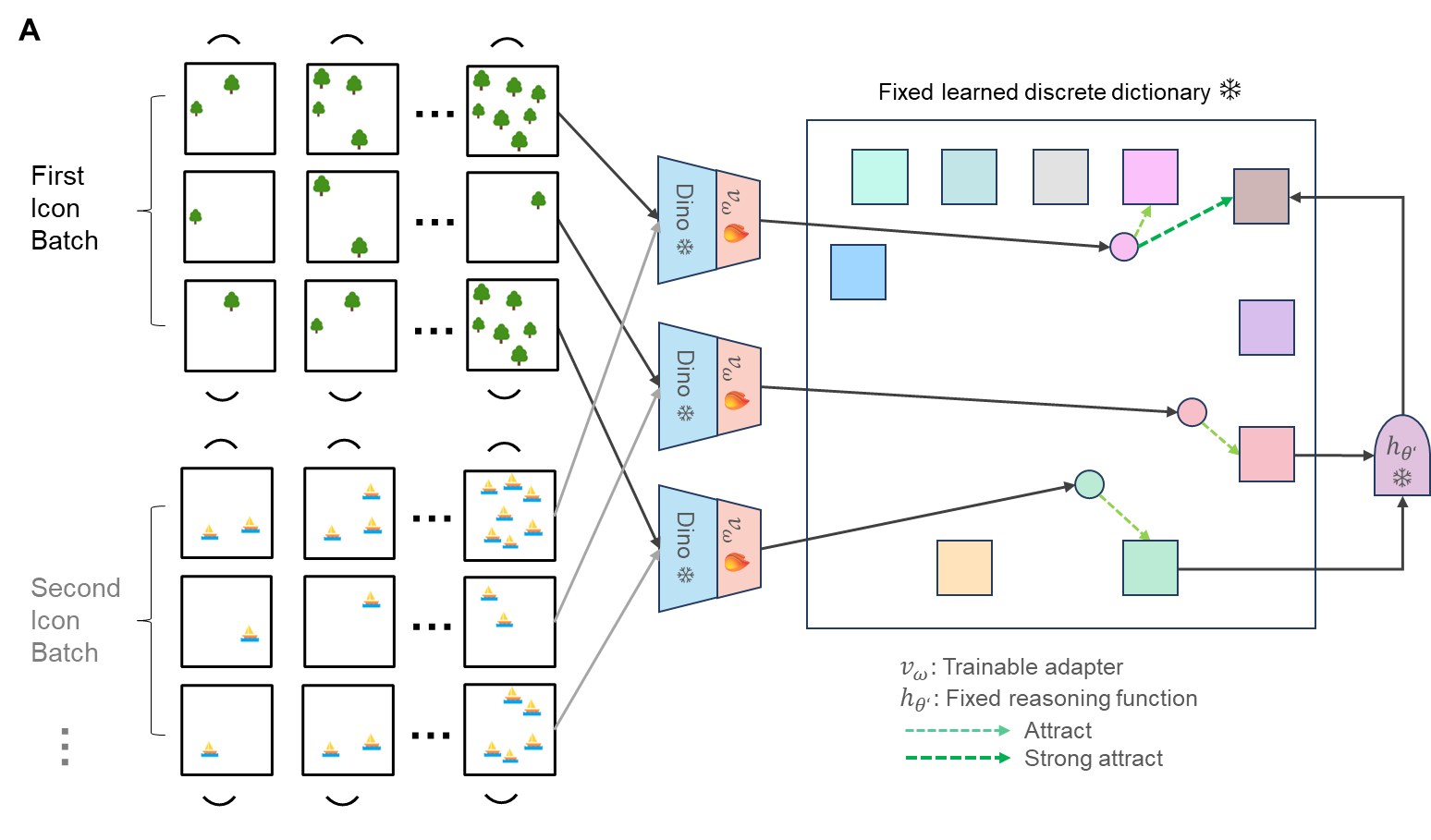}
\par\medskip
\includegraphics[width=0.96\textwidth]{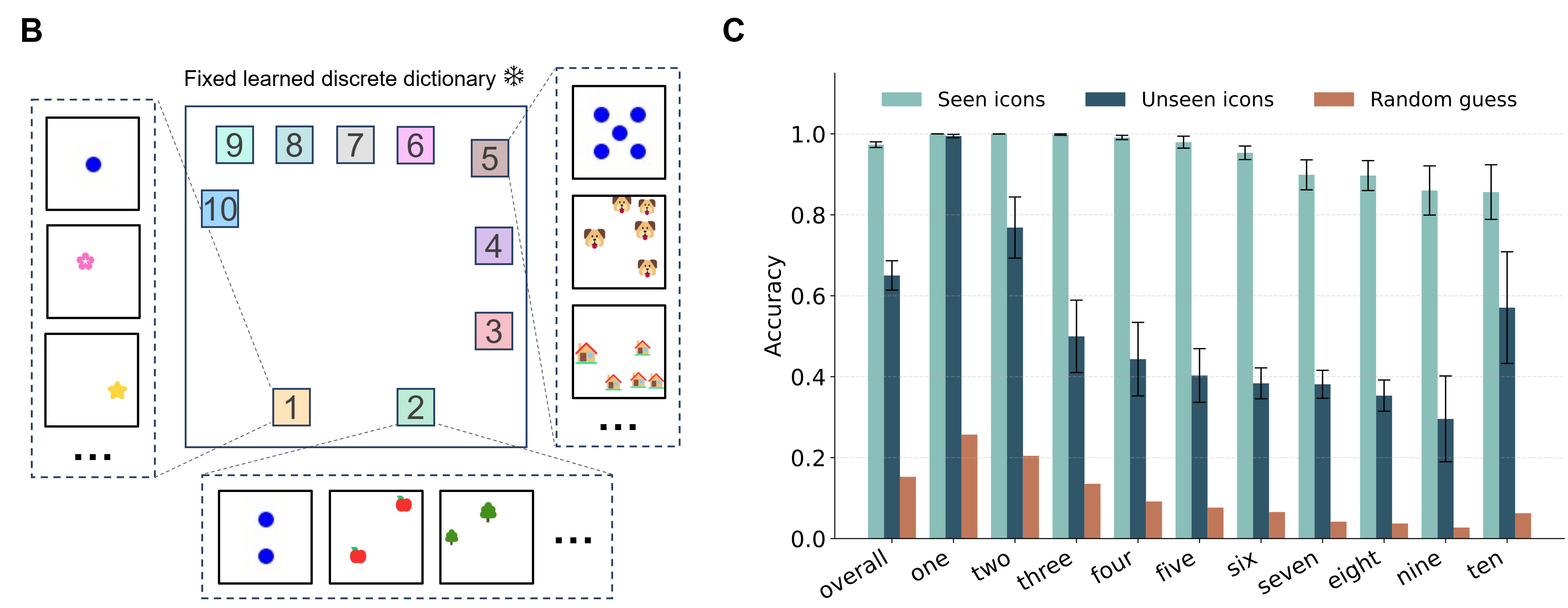}
\caption{\textbf{Perceptual adaptation to complex iconic patterns and the resulting counting accuracy.} \textbf{(A)} An illustration of our perceptual adaptation process, which enables ELPIS to further process (recognize their numbers and perform addition on) more realistic iconic patterns in a self-supervised manner. Training triplets are generated online by recursively partitioning a scene of \emph{randomly sized} and \emph{positioned} objects, drawn from \(10\) icon types, into two complementary subsets, so that addition relations become available without any numerical labels. The adaptation framework includes three components: a fixed ELPIS codebook and reasoning function \(h_{\theta'}\), a fixed DINO ViT encoder, and a trainable MLP adapter \(v_{\omega}\), which is the only module updated. Green dashed arrows denote losses that attract one representation toward another, the darker arrow marking the addition-consistency term. For stability, we restrict the ELPIS dictionary to symbols \(1 - 10\), resulting in quantization over a smaller codebook and therefore a slightly different parameterization of \(h_{\theta'}\). Correspondingly, the training data are restricted to \(1 - 10\) objects. \textbf{(B)} An illustration of how different types of iconic patterns are mapped to the correct number representations after adaptation, sharing the very symbols that originally emerged from dot patterns. \textbf{(C)} Per-number recognition accuracy on the \(10\) icon types used during adaptation (seen) and on \(5\) icon types never presented (unseen): the number representations learned by ELPIS generalize successfully to random size, location, and unseen icons. Random guess denotes sampling a count from the empirical count distribution of the evaluation set, which is non-uniform. Bars show the mean over the \(n=10\) of \(20\) independent adaptation runs meeting the training-stage convergence criterion (Methods); all \(20\) runs are reported in Supplementary Table~S2. Error bars denote s.d.}
\label{fig:main-4}
\end{figure}

To this end, we construct a new dataset that contains images of more
complex and realistic icons, with randomized sizes and non-overlapping
positions, as shown in Fig.~\ref{fig:main-1}C (see Methods). To perceive these
new patterns, we adopt DINO ViT \cite{caron2021emerging}, a
popular pretrained visual encoder that captures rich representations
through self-supervised learning. However, such a visual encoder alone
lacks the abstraction power to explicitly align inner representations to
numerical concepts \cite{basaj2021explaining,mistry2023learning}. Hence, we train a lightweight
MLP adapter \(v_{\omega}\) that projects these
representations into the existing numerical concept space---symbols
that previously emerged from simple dot patterns. Specifically, we partition
each image into two complementary parts recursively by masking a subset
of icons and, during adaptation, we enforce the numbers encoded from the
two parts to be mapped (by the existing reasoning function
\(h_{\theta'}\)) to the corresponding number of the full image, as shown
in Fig.~\ref{fig:main-4}A. Only the MLP adapter is optimized, without count labels, to map the new visual patterns to previously learned numerical symbols. Count labels are used only for post-hoc convergence screening and evaluation.

Experimental results show effective adaptation: iconic patterns can be
mapped to the same numerical symbols as dot patterns (Fig.~\ref{fig:main-4}B).
Quantitatively, Fig.~\ref{fig:main-4}C reports counting accuracies for numbers
\(1 - 10\) from the ten of twenty independent runs that met a training-stage
convergence criterion (Methods, Supplementary Section~S.1.6, and
Supplementary Table~S2). On icons seen during adaptation, ELPIS achieves
consistently high performance across numbers, with an average accuracy
of \(97\%\) and only a mild degradation as count increases. Under a more
challenging condition---testing on iconic objects never presented
during adaptation---the model retains substantial performance above
random guessing, achieving \(65\%\) average accuracy.~

Above all, these results show that ELPIS learns a symbolic proto-language not
tied to specific visual appearances. By adopting a powerful perception
module and training only a small adapter, it can be applied to more
complex visual scenarios, preserving countability. This mirrors human cognition---numerical concepts
acquired in simplified settings can be reused in diverse and
unencountered environments \cite{starkey1990numerical,togoli2021evidence}.

\subsection{Symbolic Emergence Beyond
Math}\label{symbolic-emergence-beyond-math}

We have seen that by observing images alone without symbolic labels,
ELPIS can learn numerical concepts and addition under intrinsic symmetry
constraints. A natural question follows: would the same epistemic
principle apply in another domain?
To this end, we extend our framework to the domain of sound and music.
Like mathematics, music provides a fundamental form of abstraction:
discrete pitches act as symbols analogous to natural numbers, while
scales and keys impose structural relations among them
\cite{krumhansl2001cognitive,lerdahl1996generative}.

\begin{figure}[!htbp]
\centering
\includegraphics[width=\textwidth]{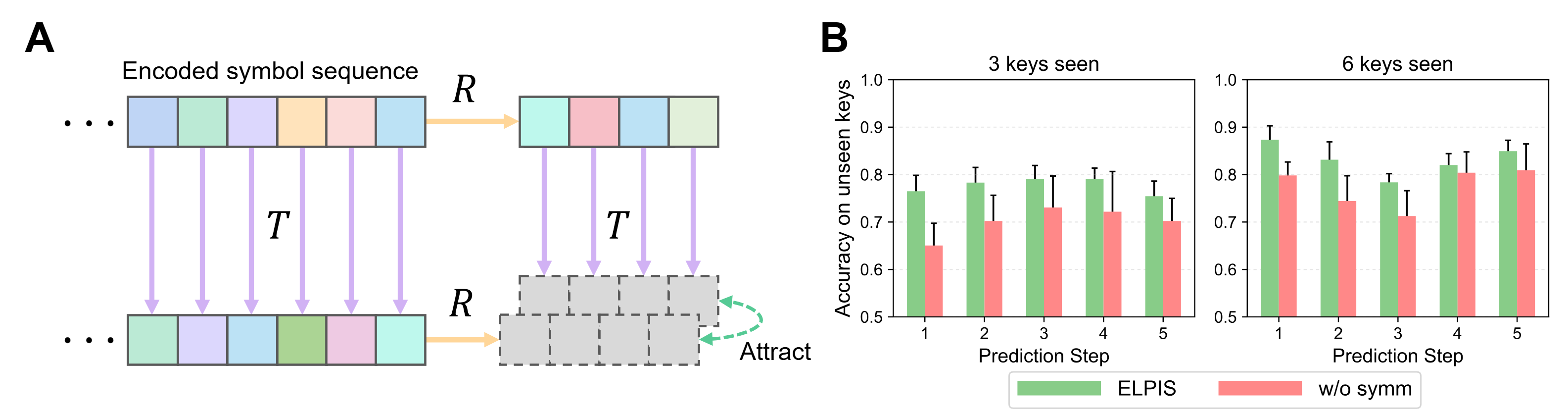}
\caption{\textbf{ELPIS in the emergence of pitches and scales.} (\textbf{A}) The intrinsic physical symmetry constraint. For any sequence of symbolic representations encoded from audio clips of notes, the model is constrained with \(T(R( \cdot )) = R(T( \cdot ))\). (\textbf{B}) Comparison of future-step prediction accuracies in learning music scales based on decoder outputs, evaluated by a pretrained pitch classifier. Two setups are shown: training and validation on (left) 3 keys or (right) 6 keys, with the remaining keys held out for testing. All models are well-trained and perform comparably on the validation set. Error bars denote s.d. over 5 independent runs.}
\label{fig:main-5}
\end{figure}

We expose ELPIS to audio clips of notes rendered sequentially as
ascending major scales within an octave. The synthesized clips retain
variations in dynamics and articulation, requiring the model to abstract
over such variability. Analogous to the number task, we train a VQ-VAE
to learn discrete representations of input signals. Here, the contextual
structure of symbols is modeled by two learned modules rather than a
single reasoning function: one captures long-term sequential symbolic
evolution (serving as \(R\)), and the other captures local
transformations between symbolic states (serving as \(T\)). Learning is
again guided by intrinsic physical symmetry: whether a major scale is
unfolded autoregressively by \(R\) before or after applying a
transformation \(T\)\emph{,} the resulting symbolic trajectory should
remain consistent (Fig.~\ref{fig:main-5}A). From a musical perspective, this suggests
that the learned representations support \emph{transposition}---the
ability to shift pitch patterns consistently across keys \cite{lerdahl2001tonal,lewin2011generalized}.
The architecture and objective are detailed in Methods, with data
construction and training details in Supplementary Sections~S.2.1--S.2.2.

We again find that ELPIS learns symbols of pitch and their
temporal dynamics on scales in different keys, demonstrating
generalization beyond memorization: it can infer the continuation of
scales it has never encountered. Fig.~\ref{fig:main-5}B shows how models trained on a
subset of keys generalize to the remaining, unseen keys, using
5-step-ahead future-prediction accuracy measured from decoded audio with
a pretrained pitch classifier. Whether trained on 3 or 6 of the 12 keys,
ELPIS (green bars) consistently outperforms the baseline (brown bars) in
5-step-ahead prediction accuracy on unseen keys, with an average
absolute gain of \(7\%\). Because held-out keys preserve the scale's interval structure while changing absolute pitches, this success requires reuse of relative pitch relations rather than memorization of trajectories in seen keys. Importantly, all models perform equally well
on the seen keys, indicating that the improvement indeed reflects the learned ability to generalize. Again, transposition is not
imposed a priori; instead, the model learns from data a local
transformation \(T\) corresponding to transposition by 1 or 2 semitones
(see Supplementary Section~S.2.5).~

\FloatBarrier

\section{Discussion}\label{sec:discussion}

In this work, we show that a language-like symbolic structure, such as natural numbers
and addition, can emerge directly from raw perceptual input via
intrinsic physical symmetry, without predefined labels or even
transformation groups. The same mechanism also uncovers musical pitch
and scale structure from raw audio, illustrating cross-domain
generality. Taken together, these results suggest that physical symmetry
provides a structural pathway through which symbolic reasoning (System
2) may arise from perceptual learning (System 1).

This organizing role of symmetry resonates with the development of
modern deep learning systems. Classical architectures such as
convolutional neural networks internalize equivariance between inputs
and representations \cite{cohen2016group,kondor2018generalization,lecun-98h}. More recent self-supervised
approaches---including Siamese and contrastive methods---exploit
invariance under input transformations for learning
\cite{caron2021emerging,oquab2023dinov2,simeoni2025dinov3,chen2020simple,caron2020unsupervised,bardes2022vicreg,grill2020bootstrap,gfeller2020spice}. Further work has begun to impose
symmetry directly on latent representations and their dynamics, yielding
interpretable low-dimensional structures
\cite{liu2023learning}. However, in such cases, the
transformation groups (e.g., translation or rotation) are externally
specified. Our work takes a step further: rather than assuming a certain
symmetry, ELPIS learns transformations from data. In this sense,
symmetry is not merely a modeling constraint, but a meta-level
organizing principle of learned representations.

This work is also related to the broad domain of concept discovery in
modern learning systems. It has been well studied that large pretrained
models already contain and imply concepts
\cite{alain2016understanding,bau2017network,peng2022copen}---e.g., concepts such as number or
pitch can often be recovered via probing
\cite{belinkov2022probing}, and some models may even use
these concepts implicitly when making predictions
\cite{kim2018interpretability,belrose2023leace,xu2024uncovering,assran2023self}. However, probing presupposes
knowing what to look for and requires labeled examples to identify the
desired concepts in the first place. In other words, a concept becomes
explicitly usable only if an external agent (typically a human)
specifies what the labels are and how they should be read out. Even
recent studies that automatically extract concepts from pretrained
latent spaces still depend on an external observer to interpret the
factors \cite{bricken2023monosemanticity,templeton2024scaling,singh2025discovering}. In contrast, our approach treats
concepts not as implicit structures to be extracted post hoc, but as
explicit outcomes of learning that can be directly operated upon by learned reasoning functions.~

Despite these results, several important directions remain open. First,
natural numbers and addition represent only the simplest prototype of
symbolic mathematical language. ELPIS does not yet acquire more advanced
numerical systems, such as positional representations that enable
unbounded compositional generalization
\cite{gobel2025cognitive}. Similarly, in music, pitch can be
organized through richer structures such as octave and pitch classes
\cite{krumhansl2001cognitive,lerdahl2001tonal}. The
emergence of such higher-order structures may require additional
mechanisms, potentially including multi-agent interaction. Second,
intrinsic physical symmetry has so far been studied in settings
involving a single class of concepts. Whether the same principle extends
to multiple interacting concept types---such as objects, relations, and
actions---remains an open question. Together, these directions point
toward a broader question: whether symmetry can serve as a general
principle for the emergence of structured, compositional languages
across domains---and, in doing so, bring emergent machine languages
closer to the expressiveness of human language
\cite{troche2014clustering,lake2017building,planer2023evolution}.



\begin{ack}
We thank Roger B. Dannenberg, Tom M. Mitchell, and Kun Zhang for reviewing earlier versions of the manuscript and providing valuable feedback. We thank Junyan Jiang, Nanfeng Chin, and Yichen Huang for participating in early-stage group discussions and providing helpful suggestions. We acknowledge Mohamed bin Zayed University of Artificial Intelligence for providing computational resources.
\end{ack}

\section*{Declarations}
\noindent\textbf{Data availability.} This study does not analyse any externally generated datasets; all visual and audio data used here are synthetic and are generated by the code available at \projectrepository{}. The exact fixed training--test split of the dot-array experiments is listed in Supplementary Table~S1.

\noindent\textbf{Code availability.} All code used in this study is available at \projectrepository{}.

\clearpage
{\footnotesize
\setlength{\bibsep}{0pt}
\bibliography{reference}
}

\clearpage
\section{Methods}\label{sec:methods}

\subsection{Number and addition datasets}

The main dot-array experiments (Figs.~\ref{fig:main-1}A, \ref{fig:main-2} and
\ref{fig:main-3}) used visual triplets \((x_m,x_n,x_p)\) representing
\(m+n=p\), with \(0\leq m,n,p\leq20\). Relations whose sums exceeded 20
were excluded. Because the reasoning function receives the concatenated
codes \([e_m,e_n]\), \((m,n)\) and \((n,m)\) were retained as different
input pairs when \(m\neq n\). The resulting 231 ordered pairs were divided
into 68 training pairs and 163 held-out pairs for the fixed-split
experiments. The exact split is listed in Supplementary Table~S1. For the
sample-efficiency analysis in Fig.~\ref{fig:main-2}B, the split was
resampled independently at each training ratio.

Each integer \(k\in\{0,\ldots,20\}\) was rendered as one fixed
\(64\times64\) RGB image containing \(k\) blue dots, with a hollow circle
for zero. Each sample contained the two addend images and the corresponding
sum image. Additional experiments replaced these prototypes with Eastern
or Western tally marks, applied Gaussian blur online, or used 16
color--shape combinations per number; these settings are described in
Supplementary Section~S.1.4.

\subsection{ELPIS architecture for visual addition}

Given an image \(x\), a CNN--MLP encoder \(f_\varphi\) produces a
continuous latent vector, which is vector-quantized into a symbolic code:
\begin{equation}
f_\phi(x)=Q_{\mathcal C}\!\left(f_\varphi(x)\right),
\qquad \phi=(\varphi,\mathcal C).
\end{equation}
The latent vector is divided into \(L\) parts, each quantized with a
shared learnable codebook \(\mathcal C\) containing \(M\) entries of
dimension \(d_s\). This product construction provides \(K=M^L\) possible
codes. We used \(L=2\), \(M=10\), and \(d_s=1\), giving 100 possible codes
and a two-dimensional quantized embedding
\(e\in\mathbb R^{Ld_s}\).

A decoder \(g_\psi\) reconstructs the image from its code,
\begin{equation}
\widehat{x}=g_\psi(e).
\end{equation}
It projects \(e\) with an MLP to a low-resolution convolutional feature
map and reconstructs the \(64\times64\) RGB image using four transposed
convolutional layers with ReLU activations.

The reasoning function \(h_\theta\) is a learned binary operator over the
same symbolic space. For codes \(e_m\) and \(e_n\), an MLP with parameters
\(\vartheta\) first produces the continuous operator output
\[
z_{m\oplus n}=\mathrm{MLP}_\vartheta([e_m,e_n]),
\]
which is quantized using \(\mathcal C\):
\begin{equation}
e_{m\oplus n}\coloneqq h_\theta(e_m,e_n)
=Q_{\mathcal C}\!\left(\mathrm{MLP}_\vartheta([e_m,e_n])\right),
\qquad \theta=(\vartheta,\mathcal C).
\end{equation}
Here, \(\oplus\) denotes the operation learned by \(h_\theta\), rather
than a predefined arithmetic operator.

\subsection{Intrinsic physical symmetry for addition}

As introduced in section ``\textit{The Emergence of Numbers and Addition}'', physical symmetry requires
\(T(R(\cdot))=R(T(\cdot))\). We construct both maps from \(h_\theta\) by
fixing a context code. Since the order of the concatenated inputs is
retained, the two argument positions give
\begin{equation}
R_b^1(a)=h_\theta(a,b),\qquad R_b^2(a)=h_\theta(b,a),
\end{equation}
and
\begin{equation}
T_c^1(a)=h_\theta(a,c),\qquad T_c^2(a)=h_\theta(c,a).
\end{equation}
The main ELPIS addition experiments use the two order-preserving
instantiations
\begin{equation}\label{eq:main-symm1}
h_\theta\!\left(h_\theta(a,b),c\right)
=h_\theta\!\left(h_\theta(a,c),b\right),
\end{equation}
and
\begin{equation}\label{eq:main-symm2}
h_\theta\!\left(c,h_\theta(b,a)\right)
=h_\theta\!\left(b,h_\theta(c,a)\right).
\end{equation}
Alternative argument-order instantiations and their ablations are
reported in Supplementary Section~S.1.5.

For encoded codes \(a,b,c\), let \(e_{(a\oplus b)\oplus c}\) denote the
code obtained by applying \(h_\theta\) successively according to the
parentheses, and analogously for the other paths. The embedding-space
symmetry loss is
\begin{equation}
\begin{aligned}
\mathcal L_{\mathrm{symm}}
={}&\left\|e_{(a\oplus b)\oplus c}
-e_{(a\oplus c)\oplus b}\right\|_2^2\\
&+\left\|e_{a\oplus(b\oplus c)}
-e_{b\oplus(a\oplus c)}\right\|_2^2.
\end{aligned}
\end{equation}

\subsection{Training objectives and optimization}

For a training triplet \((x_m,x_n,x_p)\), with \(m+n=p\), all three
images are encoded and reconstructed:
\begin{equation}
\mathcal L_{\mathrm{rec}}
=\frac{1}{3}\sum_{u\in\{m,n,p\}}
\left\|g_\psi(e_u)-x_u\right\|_2^2.
\end{equation}
The reasoning output is constrained in both image and latent spaces:
\begin{equation}
\mathcal L_{\mathrm{oper-img}}
=\left\|g_\psi(e_{m\oplus n})-x_p\right\|_2^2,
\qquad
\mathcal L_{\mathrm{oper-z}}
=\left\|e_{m\oplus n}-e_p\right\|_2^2.
\end{equation}

For any continuous vector \(z\) and its quantized code \(e\), the
vector-quantization loss is
\begin{equation}
\mathcal L_{\mathrm{VQ}}(e,z)
=\lambda_{\mathrm{emb}}\left\|e-\mathrm{sg}[z]\right\|_2^2
+\lambda_{\mathrm{com}}\left\|z-\mathrm{sg}[e]\right\|_2^2,
\end{equation}
where \(\mathrm{sg}[\cdot]\) denotes stop-gradient,
\(\lambda_{\mathrm{emb}}=0.01\), and
\(\lambda_{\mathrm{com}}=0.0025\). It is applied to both encoder and
reasoning outputs:
\begin{equation}
\mathcal L_{\mathrm{VQ}}^{\mathrm{enc}}
=\frac{1}{3}\sum_{u\in\{m,n,p\}}
\mathcal L_{\mathrm{VQ}}\!\left(e_u,f_\varphi(x_u)\right),
\qquad
\mathcal L_{\mathrm{VQ}}^{\mathrm{op}}
=\mathcal L_{\mathrm{VQ}}\!\left(e_{m\oplus n},z_{m\oplus n}\right).
\end{equation}

The complete objective is
\begin{equation}
\mathcal L
=\mathcal L_{\mathrm{rec}}
+\mathcal L_{\mathrm{VQ}}^{\mathrm{enc}}
+\lambda_{\mathrm{img}}\mathcal L_{\mathrm{oper-img}}
+\lambda_{\mathrm z}\mathcal L_{\mathrm{oper-z}}
+\lambda_{\mathrm{symm}}\mathcal L_{\mathrm{symm}}
+\lambda_{\mathrm{VQ+}}\mathcal L_{\mathrm{VQ}}^{\mathrm{op}},
\end{equation}
with \(\lambda_{\mathrm{img}}=3.0\),
\(\lambda_{\mathrm z}=0.02\),
\(\lambda_{\mathrm{symm}}=0.02\), and
\(\lambda_{\mathrm{VQ+}}=0.5\). Models were optimized with Adam at a
learning rate of \(10^{-4}\), using batch size 128 for 50,000 epochs.
Training data were shuffled each epoch.

\subsection{Baselines and repeated runs}

All visual-addition comparisons used the same symbolic capacity and
optimizer settings unless otherwise stated. The model without symmetry
used the same encoder, decoder, reasoning function, and operation losses,
but set \(\lambda_{\mathrm{symm}}=0\). The reconstruction-only baseline
trained only the VQ-VAE reconstruction branch, without operation-level
or symmetry losses. At test time, a randomly initialized, untrained
reasoning function was used for addition and interpolation predictions.
The ceiling model used the same
architecture and no-symmetry objective as the model without symmetry, but
was trained on all 231 ordered addend pairs. The random baseline used
randomly assigned symbolic representations for the orderliness and
subtraction analyses.

Fixed-split results were summarized over 20 independent random
initializations. For the sample-efficiency analysis, the train--test split
was resampled for each run at each training ratio. For subtraction
transfer, each independently trained addition model was evaluated with
independently initialized subtraction heads; the complete nested
repeated-run protocol is given in Supplementary Section~S.1.3.

\subsection{Evaluation of learned numerical representations}

\textbf{Addition accuracy.}
Let \(\mathcal T_{\mathrm{add}}\) be the held-out set of ordered addend
pairs. Under Hard Matching, a query \((m,n)\), with \(p=m+n\), is correct
only when its reasoning output equals the discrete code encoded from the
target image:
\begin{equation}
\mathrm{Acc}_{\mathrm{add}}^{\mathrm{hard}}
=\frac{1}{|\mathcal T_{\mathrm{add}}|}
\sum_{(m,n)\in\mathcal T_{\mathrm{add}}}
\indicator[e_{m\oplus n}=e_{m+n}].
\end{equation}
Complementary Distance-based Matching assigns a prediction to its nearest
encoded integer code; its definition is given in Supplementary
Section~S.1.2.1 and the corresponding results in Supplementary
Section~S.1.3.

\textbf{Interpolation accuracy.}
For adjacent integer codes, we construct midpoint representations
\begin{equation}
e_{k+0.5}=\frac{1}{2}(e_k+e_{k+1}).
\end{equation}
For each training relation \((m,n,p)\), with \(p=m+n\), we form up to two
queries by shifting one half-unit between the operands while preserving
the sum:
\begin{equation}
(u,v,p)=(m-0.5,n+0.5,p)
\quad\text{or}\quad
(u,v,p)=(m+0.5,n-0.5,p).
\end{equation}
Queries are retained only when both midpoint operands are defined by
neighboring codes within \([0,20]\); duplicates are removed. Let
\(\mathcal T_{\mathrm{interp}}\) be the resulting set and
\(\widehat e_{u,v}^{\,\mathrm{interp}}=h_\theta(e_u,e_v)\). Hard Matching
interpolation accuracy is
\begin{equation}
\mathrm{Acc}_{\mathrm{interp}}^{\mathrm{hard}}
=\frac{1}{|\mathcal T_{\mathrm{interp}}|}
\sum_{(u,v,p)\in\mathcal T_{\mathrm{interp}}}
\indicator[\widehat e_{u,v}^{\,\mathrm{interp}}=e_p].
\end{equation}
The complementary Distance-based criterion is defined in Supplementary
Section~S.1.2.2, with results in Supplementary Section~S.1.3.

\textbf{Orderliness.}
For the number codes \(E=\{e_0,\ldots,e_{20}\}\), let
\(\mathrm{NN}_{>i}(e_i)\) and \(\mathrm{NN}_{<i}(e_i)\) be the
Euclidean-nearest codes among \(\{e_j:j>i\}\) and
\(\{e_j:j<i\}\), respectively. With \(n=21\), we compute
\begin{equation}
\mathrm{Orderliness}(E)
=\frac{1}{2n-2}
\left[
\sum_{i=0}^{n-2}\indicator[\mathrm{NN}_{>i}(e_i)=e_{i+1}]
+\sum_{i=1}^{n-1}\indicator[\mathrm{NN}_{<i}(e_i)=e_{i-1}]
\right].
\end{equation}
Thus, the score is the fraction of directional comparisons for which the
nearest code is the next numerical neighbor.

\textbf{Subtraction transfer.}
We use all 231 non-negative subtraction pairs
\begin{equation}
\mathcal T_{\mathrm{sub}}
=\{(m,n):m,n\in\{0,\ldots,20\},\ m\geq n\},
\end{equation}
with target \(d=m-n\). The encoder and codebook learned from addition are
frozen, and a new head \(h_\rho^{\mathrm{sub}}(e_m,e_n)\) is trained to
produce logits \(\widehat y_{m,n}\in\mathbb R^{21}\). The predicted result
is
\[
\widehat d_{m,n}
=\arg\max_{k\in\{0,\ldots,20\}}\widehat y_{m,n}^{(k)}.
\]
We split \(\mathcal T_{\mathrm{sub}}\) into
\(\mathcal T_{\mathrm{sub}}^{\mathrm{train}}\), containing 152 pairs,
and a disjoint 79-pair test set
\(\mathcal T_{\mathrm{sub}}^{\mathrm{test}}\). The head is trained by
supervised cross-entropy on the training set. No symmetry constraint or
other additional regularization is applied during this stage. Accuracy is
\begin{equation}
\mathrm{Acc}_{\mathrm{sub}}
=\frac{1}{|\mathcal T_{\mathrm{sub}}^{\mathrm{test}}|}
\sum_{(m,n)\in\mathcal T_{\mathrm{sub}}^{\mathrm{test}}}
\indicator[\widehat d_{m,n}=m-n].
\end{equation}

\subsection{Perceptual adaptation to complex iconic patterns}

A pretrained dot-array ELPIS model supplies the fixed numerical space
used for icon adaptation. We freeze the MLP parameters \(\vartheta\) of
its reasoning function and extract the codes associated with numbers
1--10 from a reference evaluation set:
\begin{equation}
\mathcal C'=\{e_1^*,\ldots,e_{10}^*\}.
\end{equation}
This restricted dictionary remains fixed, and the adapted reasoning
function is
\begin{equation}
h_{\theta'}(e_m,e_n)
=Q_{\mathcal C'}\!\left(\mathrm{MLP}_\vartheta([e_m,e_n])\right),
\qquad \theta'=(\vartheta,\mathcal C').
\end{equation}

A frozen DINO ViT-S/8 encoder \(f_{\mathrm{DINO}}\)
\cite{caron2021emerging} produces a
384-dimensional feature vector for each image. The trainable adapter
\(v_\omega\) maps this feature into the ELPIS latent space. It is a
three-hidden-layer MLP with widths \([1024,1024,1024]\), LeakyReLU
activations with negative slope 0.01, and no normalization. Only
\(\omega\) is optimized, using Adam with learning rate \(10^{-4}\).

Training triplets are generated online by recursively partitioning icon
scenes. We first place \(p_0=10\) non-overlapping objects with randomized
sizes and positions on a \(224\times224\) canvas. For a current set of
\(p\) objects, we sample \(m\) uniformly from
\(\{1,\ldots,p-1\}\), set \(n=p-m\), and render the full set \(x_p\) and
its two complementary subsets \(x_m\) and \(x_n\). The larger subset then
becomes the current set, and the procedure repeats until \(p<2\) or the
iteration limit is reached.

For \(u\in\{m,n,p\}\), the adapter output and its quantized code are
\begin{equation}
z_u=v_\omega(f_{\mathrm{DINO}}(x_u)),
\qquad e_u=Q_{\mathcal C'}(z_u).
\end{equation}
The frozen reasoning function composes the subset codes,
\begin{equation}
e_{m\oplus n}\coloneqq h_{\theta'}(e_m,e_n),
\end{equation}
and addition consistency is enforced with
\begin{equation}
\mathcal L_+
=\left\|\mathrm{sg}(e_{m\oplus n})-e_p\right\|_2^2
+\left\|e_{m\oplus n}-\mathrm{sg}(e_p)\right\|_2^2.
\end{equation}
Using the VQ loss defined above with the fixed dictionary \(\mathcal C'\),
we set
\begin{equation}
\mathcal L_{\mathrm{VQ}}^{\mathrm{adp}}(x_u)
=\mathcal L_{\mathrm{VQ}}(e_u,z_u),
\qquad
\mathcal L_{\mathrm{VQ}}^{mn}
=\mathcal L_{\mathrm{VQ}}\!\left(
e_{m\oplus n},\mathrm{MLP}_\vartheta([e_m,e_n])\right).
\end{equation}

Because adaptation does not reconstruct the icon image, we discourage
single-code collapse using the minimum separation between the ten fixed
codes,
\begin{equation}
\delta_{\mathrm{col}}
=\min_{i\neq j}\|e_i^*-e_j^*\|_2.
\end{equation}
For each triplet, let
\[
D(e_m,e_n,e_p)
=\max\{d(e_m,e_n),d(e_m,e_p),d(e_n,e_p)\},
\]
where \(d\) is Euclidean distance. The collapse loss is applied to both
\((e_m,e_n,e_p)\) and \((e_m,e_n,e_{m\oplus n})\):
\begin{equation}
\mathcal L_{\mathrm{col}}
=\mathrm{ReLU}\!\left(\delta_{\mathrm{col}}-D(e_m,e_n,e_p)\right)
+\mathrm{ReLU}\!\left(
\delta_{\mathrm{col}}-D(e_m,e_n,e_{m\oplus n})\right).
\end{equation}
The total adaptation objective is
\begin{equation}
\mathcal L_{\mathrm{adp}}
=\sum_{u\in\{m,n,p\}}\mathcal L_{\mathrm{VQ}}^{\mathrm{adp}}(x_u)
+\mathcal L_{\mathrm{VQ}}^{mn}
+\lambda_+\mathcal L_+
+\lambda_{\mathrm{col}}\mathcal L_{\mathrm{col}},
\end{equation}
with \(\lambda_+=\lambda_{\mathrm{col}}=1\).

We evaluate \(224\times224\) RGB scenes containing the ten icon types
used during adaptation and five unseen icon types. Each adapter output is
assigned to its nearest member of \(\mathcal C'\), whose associated
integer gives the predicted count. The random-guess reference samples
from the empirical count distribution of the evaluation set. Count
labels are not used in the adaptation objective; training-set counting
accuracy is used to identify collapsed runs. A run is classified as
converged when its average training accuracy exceeds 0.40. Of 20
independent runs, 10 met this criterion and are summarized in
Fig.~\ref{fig:main-4}; examples and results for all runs are reported in
Supplementary Section~S.1.6 and Supplementary Table~S2.

\subsection{Music-scale data}

For the music experiment (Fig.~\ref{fig:main-5}), we synthesized
monophonic saxophone notes forming ascending major scales in all 12 keys
within a single octave and converted them to mel-spectrogram segments.
In the three-key setting, C, E, and G\# were used for training and
validation; in the six-key setting, C, G, D, A, E, and B were used. The
remaining keys were held out for testing, so generalization required
continuing scales in keys not observed during training.

\subsection{ELPIS architecture for music}

The music model takes spectrogram segments of individual notes within
scales as input. It consists of a ResNet-like convolutional sequence
autoencoder with a VQ bottleneck and two trainable modules for contextual
structure: a \textbf{neural unfolding module} that captures long-term
symbolic evolution (serving as \(R\)), and a \textbf{neural transition
module} that captures local transformations between symbolic states
(serving as \(T\)).

The transition module was trained on adjacent pairs of encoded notes to learn code-to-code transition probabilities. The resulting transition operator was applied element-wise to each symbol sequence.

\textbf{Encoder:} A residual convolutional encoder \(f_{\theta}\) maps
each input spectrogram segment \(x\) to a latent vector
\(z=f_{\theta}(x)\) of dimension \(D=128\). Its layer configuration is
given in Supplementary Section~S.2.2.

\textbf{Vector quantization bottleneck:} Each encoded latent \(z\) is
mapped to a symbol embedding \(e\) by nearest-neighbor lookup in a
codebook \(c \in \mathbb{R}^{N_{\text{atoms}} \times D}\), where
\(N_{\text{atoms}}\) is the number of codebook entries. The embeddings
of successive notes form a symbol sequence:

\begin{equation}
e = \text{VQ}(z;c) = \operatorname*{arg\,min}_{c_i \in c}\left\| z - c_i \right\|_{2}.
\end{equation}

We set \(N_{\text{atoms}} = 24\) to allow a mild redundancy of \(100\%\)
beyond the 12 pitch classes.

\textbf{Decoder:} The decoder \(g_{\psi}\) reconstructs the input from
the quantized symbol \(e\): \(\widehat{x} = g_{\psi}(e)\). Its layer
configuration is given in Supplementary Section~S.2.2.

\textbf{Neural unfolding module:} The unfolding module \(h_{\zeta}\) in
the music task is autoregressive --- each symbol in a scale is predicted
sequentially conditioned on previously generated symbols. Therefore,
this module captures the long-term contextual structure of
representations. Suppose the unfolding module generates \(b\) future
symbols given \(a\) previous ones, we have:

\begin{equation}
{\widetilde{e}}_{a+1:a+b} = h_{\zeta}^{(b)}\left( e_{1:a} \right).
\end{equation}

We adopt a single-layer recurrent neural network (RNN) for the unfolding
module. Its hidden size and implementation details are given in
Supplementary Section~S.2.2.

\textbf{Neural transition module:} The function of the neural transition
module is learning a probable transition from one symbol to another,
acting as \(T\) in physical symmetry. To this end, this module needs to
compute the transition probabilities between two vectors. The transition
module \(k_{\eta}\) is implemented as a 2-layer feed-forward energy
network mapping from dimension \(2 \times D\) to a scalar, where an
energy score is predicted given two input symbols.

Suppose two vectors \(u\) and \(v\), the energy score is computed as
\(E = k_{\eta}(u,v)\). We apply Softmax on top of the energy scores to
estimate the probability of one vector transitioning to another,
considering all possible candidates from the codebook. Denoting the
transition probability matrix as
\(P = [p_{ij}]_{N_{\text{atoms}} \times N_{\text{atoms}}}\),
we have:

\begin{equation}
p_{ij} = P\left( e_{t + 1} = c_j \middle| e_t = c_i \right)
= \frac{\exp\left( k_{\eta}\left( c_i,c_j \right)/\tau \right)}
{\sum_{k=1}^{N_{\text{atoms}}}{\exp\left( k_{\eta}\left( c_i,c_k \right)/\tau \right)}}.
\end{equation}

Here, \(\tau\) is the Softmax temperature.

\subsection{Intrinsic physical symmetry for music}

We compare two ways of generating the
continuation of a scale: 1) continuing the scale first with unfolding
then applying transition on the resulting sequence; 2) applying
transition on the input scale first, then continuing the resulting
sequence with unfolding. According to the symmetry principle, the two
resulting sequences should coincide.

Denoting applying continuation as \(R\), continuing a sequence of length
\(p\) for \(r\) steps can be written as:

\begin{equation}
R\left( e_{1:p} \right) = h_{\zeta}^{(r)}\left( e_{1:p} \right).
\end{equation}

In practice, we fix \(p\) to 7 and randomly choose \(r\) from 1 to 4.

Denoting applying transition as \(T\), we define the transition of a
sequence as applying the transition operator to each element of the
sequence:

\begin{equation}
T\left( e_{1:p} \right) = \left(T(e_1),\ldots,T(e_p)\right).
\end{equation}
Each input to \(T\), including a symbol predicted by \(R\), is first
quantized to its nearest codebook vector.

During training, we sample one codebook-to-codebook transformation for
each latent sequence using Gumbel--Softmax with a straight-through
gradient estimator. The same sampled transformation is applied to every
symbol in that sequence and reused in both symmetry paths. For each
sequence, we first sample a Gumbel noise matrix:

\begin{equation}
g = [g_{ij}]_{N_{\text{atoms}} \times N_{\text{atoms}}}.
\end{equation}

where \(g_{ij}=-\log(-\log u_{ij})\) and
\(u_{ij}\sim\text{Uniform}(0,1)\). The noise perturbs the transition
energy scores, producing row-wise Gumbel--Softmax probabilities:

\begin{equation}
\pi_{ij}
= \frac{\exp\left( \left( k_{\eta}\left( c_i,c_j \right) + g_{ij} \right)/\tau \right)}
{\sum_{\ell=1}^{N_{\text{atoms}}}{\exp\left( \left( k_{\eta}\left( c_i,c_\ell \right) + g_{i\ell} \right)/\tau \right)}}.
\end{equation}

The highest probability in each row selects its transformed codebook
symbol. Let \(S_i\) denote the one-hot sample from the \(i\)-th row:

\begin{equation}
S_i = \text{onehot}\left( \operatorname*{arg\,max}_{j} \pi_{ij} \right).
\end{equation}

With \(\pi_i=(\pi_{i1},\ldots,\pi_{iN_{\text{atoms}}})\) and
stop-gradient \(\mathrm{sg}[\cdot]\), the straight-through sample is
\(\widetilde S_i=S_i-\mathrm{sg}[\pi_i]+\pi_i\). The transformed symbol is
the weighted sum of codebook vectors selected by this sample:

\begin{equation}
T(c_i) = \sum_{j=1}^{N_{\text{atoms}}}\widetilde S_{ij}c_j.
\end{equation}

Finally, the symmetry between transition and continuation is enforced by
penalizing the squared distance between the two continuation paths:

\begin{equation}
\mathcal{L}_{\mathrm{symm}}^{\mathrm{music}} = \left\| T\left( R\left( \mathbf{e} \right) \right) - R\left( T\left( \mathbf{e} \right) \right) \right\|_{2}^{2}.
\end{equation}

\subsection{Training objectives and comparison protocol for music}

There are three learning objectives in general: 1)
\textbf{Reconstruction}: The model should provide stable quantized
latents that are able to reconstruct the inputs; 2) \textbf{Dynamics}:
Both dynamic-modeling networks should fit the learned quantized latents;
3) \textbf{Physical symmetry}: applying the symmetry constraints to
guide the learning of all modules.

\textbf{Reconstruction}: the model learns to reconstruct input
spectro-temporal patches from the quantized latent \(e\) via a mean
squared error (MSE) loss:

\begin{equation}
\mathcal{L}_{\text{recon}} = \left\| \mathbf{x} - \widehat{\mathbf{x}} \right\|_{2}^{2}.
\end{equation}

Additionally, a commitment loss encourages the encoder outputs \(z\) to
stay close to the selected codebook entries \(e\) so that the VQ layer
produces stable symbols:

\begin{equation}
\mathcal{L}_{\text{commit}} = \left\| \mathbf{z} - \mathrm{sg}[\mathbf{e}] \right\|_{2}^{2}.
\end{equation}

where \(\mathrm{sg}[\cdot]\) denotes the stop-gradient
operation, as this term only updates the encoder. We adopt the rotation
trick to improve gradient estimation during training \cite{fifty2025restructuring}. The VQ
codebook \(c\) is updated using exponential moving average (EMA) of
previous assignments. We also normalize the codebook entries to zero
mean and unit variance after each update to stabilize training.

\textbf{Dynamics}: the neural unfolding RNN is trained to predict the
next symbol in a sequence given previous ones using MSE loss. For a
sequence of \(n\) symbols, we have:

\begin{equation}
\mathcal{L}_{\text{unfolding}} = \sum_{i = 2}^{n}\left\| \mathbf{e}_{i} - {\widetilde{\mathbf{e}}}_{i} \right\|_{2}^{2}.
\end{equation}

We use teacher forcing during training, i.e., the previous symbols
encoded from inputs instead of the RNN's own
predictions are fed into the RNN. The teacher forcing ratio is set to
0.9, meaning that there is a 10\% chance that the RNN uses its own
predictions as input to simulate free-running generation.

The neural transition network should learn to assign higher
probabilities to those transitions that appeared in the encoded
sequences. We consider the short-term transition in every 2-gram, i.e.,
adjacent symbols. The energy function is trained to maximize the score
of each observed next symbol among all codebook candidates:

\begin{equation}
\mathcal{L}_{\text{transition}} = - \mathbb{E}_{t}\left[
\log\frac{\exp\left( k_{\eta}\left( \mathbf{e}_{t},\mathbf{e}_{t+1} \right)/\tau \right)}
{\sum_{j=1}^{N_{\text{atoms}}}{\exp\left( k_{\eta}\left( \mathbf{e}_{t},c_j \right)/\tau \right)}}
\right].
\end{equation}

In implementation, the transition network receives multiple optimization
updates before each update of the main model.

The overall training objective is the weighted sum of the above losses:

\begin{equation}
\mathcal{L}_{\text{ELPIS}} = \mathcal{L}_{\text{recon}} + \beta\mathcal{L}_{\text{commit}} + \gamma\mathcal{L}_{\text{unfolding}} + \rho\mathcal{L}_{\text{transition}} + \lambda\mathcal{L}_{\mathrm{symm}}^{\mathrm{music}}.
\end{equation}

In our experiments, we set \(\beta\), \(\gamma\) and \(\rho\) to 1, and
\(\lambda\) to 0.2.

The baseline used the same
architecture and training protocol but omitted
\(\mathcal L_{\mathrm{symm}}^{\mathrm{music}}\). Five models were trained
for each key setting.

\subsection{Evaluation of music-scale continuation}

Generalization was evaluated by predicting five future symbols from a
seven-note prompt in a held-out key. Predicted symbols were decoded to
spectrograms and assessed by a separately trained 12-class pitch
classifier. Pitch labels were used to train the separate classifier and
for post-hoc evaluation and analysis, but not to train ELPIS. Predictions
were also evaluated in symbolic space by assigning each codebook entry
to the pitch class it most frequently encoded among labeled test items.
Dataset synthesis,
model implementation, training settings, and the two evaluation protocols
are detailed in Supplementary Sections~S.2.1--S.2.5.

\subsection{Use of large language models}

Large language models (ChatGPT, OpenAI) were used only to improve the
language of the manuscript text. They were not used in the design,
implementation, or analysis of the study, nor to derive or interpret the
results. All text was reviewed, verified, and approved by the authors, who
take responsibility for the content of the manuscript.

\clearpage
\appendix
\section*{Supplementary Information}

\setcounter{equation}{0}
\renewcommand{\theequation}{S\arabic{equation}}
\renewcommand{\theHequation}{S\arabic{equation}}
\setcounter{table}{0}
\renewcommand{\thetable}{S\arabic{table}}
\renewcommand{\theHtable}{S\arabic{table}}
\setcounter{figure}{0}
\renewcommand{\thefigure}{S.\arabic{figure}}
\renewcommand{\theHfigure}{suppfig.\arabic{figure}}

\section*{S.1. Supplementary Methods and Results for Visual
Addition}\label{s.1.-supplementary-methods-and-results-for-visual-addition}

The main Methods provide the architecture, training objectives, and
primary evaluation protocols. This section lists the exact fixed split
and complementary Distance-based Matching criteria, then reports
additional experiments and analyses, including a comparison of symmetry
variants.

\subsection*{S.1.1. Exact Fixed Split}\label{s.1.1.-training-details}

Table~\ref{tab:addition-split} lists the 68 training and 163 held-out
ordered addend pairs used in the fixed-split dot-array experiments. Rows
are grouped by the first addend \(m\); the two columns list the
corresponding second addends \(n\).

\begingroup
\footnotesize
\setlength{\tabcolsep}{4pt}
\begin{longtable}{@{}r p{0.30\linewidth} p{0.50\linewidth}@{}}
\caption{\textbf{Train--test split of ordered addend pairs in the addition setting.}
Rows are grouped by the first addend \(m\). The seen and unseen columns list
the second addends \(n\) assigned to the training and test sets,
respectively.}\label{tab:addition-split}\\
\toprule
\(m\) & Seen \(n\) & Unseen \(n\) \\
\midrule
\endfirsthead
\toprule
\(m\) & Seen \(n\) & Unseen \(n\) \\
\midrule
\endhead
\bottomrule
\endlastfoot
0 & 0, 2, 5, 6, 10, 12, 13, 15, 20 & 1, 3, 4, 7, 8, 9, 11, 14, 16, 17, 18, 19 \\
1 & 0, 1, 3, 15, 16, 19 & 2, 4, 5, 6, 7, 8, 9, 10, 11, 12, 13, 14, 17, 18 \\
2 & 1, 2, 4, 6, 7, 13, 15 & 0, 3, 5, 8, 9, 10, 11, 12, 14, 16, 17, 18 \\
3 & 0, 2, 3, 4, 5, 7, 8, 14, 16 & 1, 6, 9, 10, 11, 12, 13, 15, 17 \\
4 & 9, 10, 14, 15 & 0, 1, 2, 3, 4, 5, 6, 7, 8, 11, 12, 13, 16 \\
5 & 7, 11, 15 & 0, 1, 2, 3, 4, 5, 6, 8, 9, 10, 12, 13, 14 \\
6 & 1, 3, 5, 7, 14 & 0, 2, 4, 6, 8, 9, 10, 11, 12, 13 \\
7 & 0, 4, 11 & 1, 2, 3, 5, 6, 7, 8, 9, 10, 12, 13 \\
8 & 5, 8 & 0, 1, 2, 3, 4, 6, 7, 9, 10, 11, 12 \\
9 & 1, 7, 9, 10 & 0, 2, 3, 4, 5, 6, 8, 11 \\
10 & 1, 5, 6, 7 & 0, 2, 3, 4, 8, 9, 10 \\
11 & 1 & 0, 2, 3, 4, 5, 6, 7, 8, 9 \\
12 & 2, 6, 7 & 0, 1, 3, 4, 5, 8 \\
13 & -- & 0, 1, 2, 3, 4, 5, 6, 7 \\
14 & 0, 1 & 2, 3, 4, 5, 6 \\
15 & 3 & 0, 1, 2, 4, 5 \\
16 & -- & 0, 1, 2, 3, 4 \\
17 & 0, 2, 3 & 1 \\
18 & 1, 2 & 0 \\
19 & -- & 0, 1 \\
20 & -- & 0 \\
\end{longtable}
\endgroup

\subsection*{S.1.2. Complementary Distance-based Matching}
\label{s.1.2.-evaluation-metrics}

The primary Hard Matching metrics and their query sets are defined in
Methods. Here we give the complementary criteria used for the
supplementary analyses.

\subsubsection*{S.1.2.1. Addition Distance-based Matching}

For a predicted addition code
\(e_{m\oplus n}=h_\theta(e_m,e_n)\), Distance-based Matching selects the
nearest encoded integer code:
\begin{equation}
\widehat c_{m,n}^{\,\mathrm{dist}}
=\arg\min_{k\in\{0,\ldots,20\}}
\left\|e_{m\oplus n}-e_k\right\|_2^2.
\end{equation}
With the held-out query set \(\mathcal T_{\mathrm{add}}\), accuracy is
\begin{equation}
\mathrm{Acc}_{\mathrm{add}}^{\mathrm{dist}}
=\frac{1}{|\mathcal T_{\mathrm{add}}|}
\sum_{(m,n)\in\mathcal T_{\mathrm{add}}}
\indicator[\widehat c_{m,n}^{\,\mathrm{dist}}=m+n].
\end{equation}

\subsubsection*{S.1.2.2. Interpolation Distance-based Matching}

For the interpolation set \(\mathcal T_{\mathrm{interp}}\) defined in
Methods, let
\(\widehat e_{u,v}^{\,\mathrm{interp}}=h_\theta(e_u,e_v)\).
Distance-based Matching assigns this prediction to the nearest encoded
integer code:
\begin{equation}
\widehat c_{u,v}^{\,\mathrm{dist}}
=\arg\min_{k\in\{0,\ldots,20\}}
\left\|\widehat e_{u,v}^{\,\mathrm{interp}}-e_k\right\|_2^2.
\end{equation}
The corresponding accuracy is
\begin{equation}
\mathrm{Acc}_{\mathrm{interp}}^{\mathrm{dist}}
=\frac{1}{|\mathcal T_{\mathrm{interp}}|}
\sum_{(u,v,p)\in\mathcal T_{\mathrm{interp}}}
\indicator[\widehat c_{u,v}^{\,\mathrm{dist}}=p].
\end{equation}

\subsection*{S.1.3. Additional Blue-Dot Results and Repeated-Run
Details}\label{s.1.3.-additional-experimental-details-on-blue-dots-arrays}

This section provides the complete blue-dot prototype gallery, results
under the complementary Distance-based Matching criterion, qualitative
predictions, and the nested repeated-run design used for subtraction
transfer.

\begin{figure}[!htbp]
\centering
\includegraphics[width=0.56\linewidth]{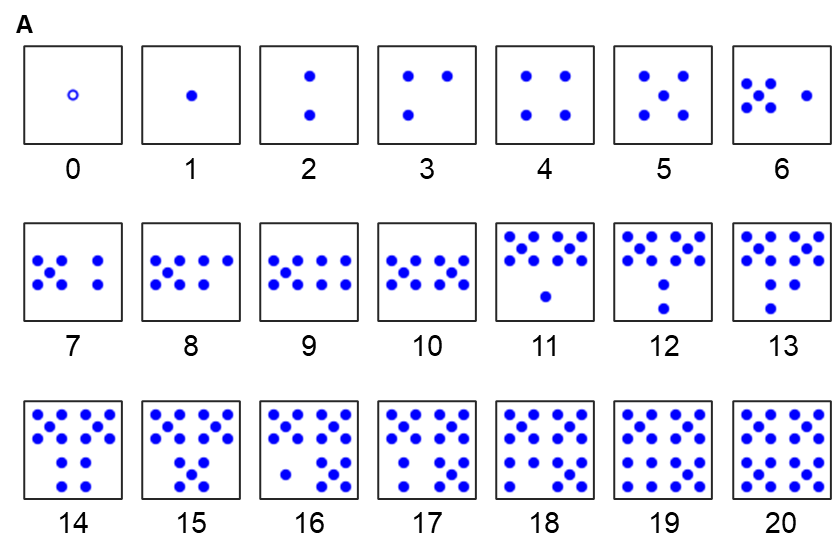}
\par\smallskip
\includegraphics[width=0.56\linewidth]{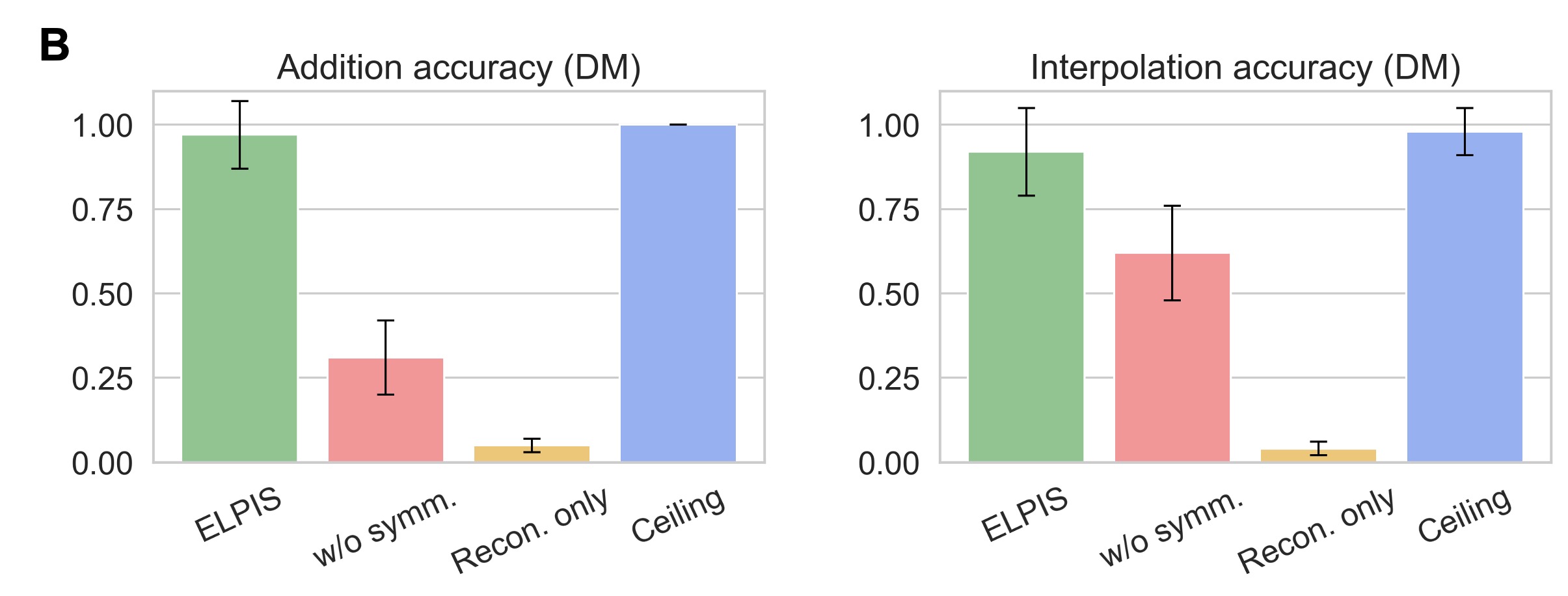}
\par\smallskip
\includegraphics[width=0.56\linewidth]{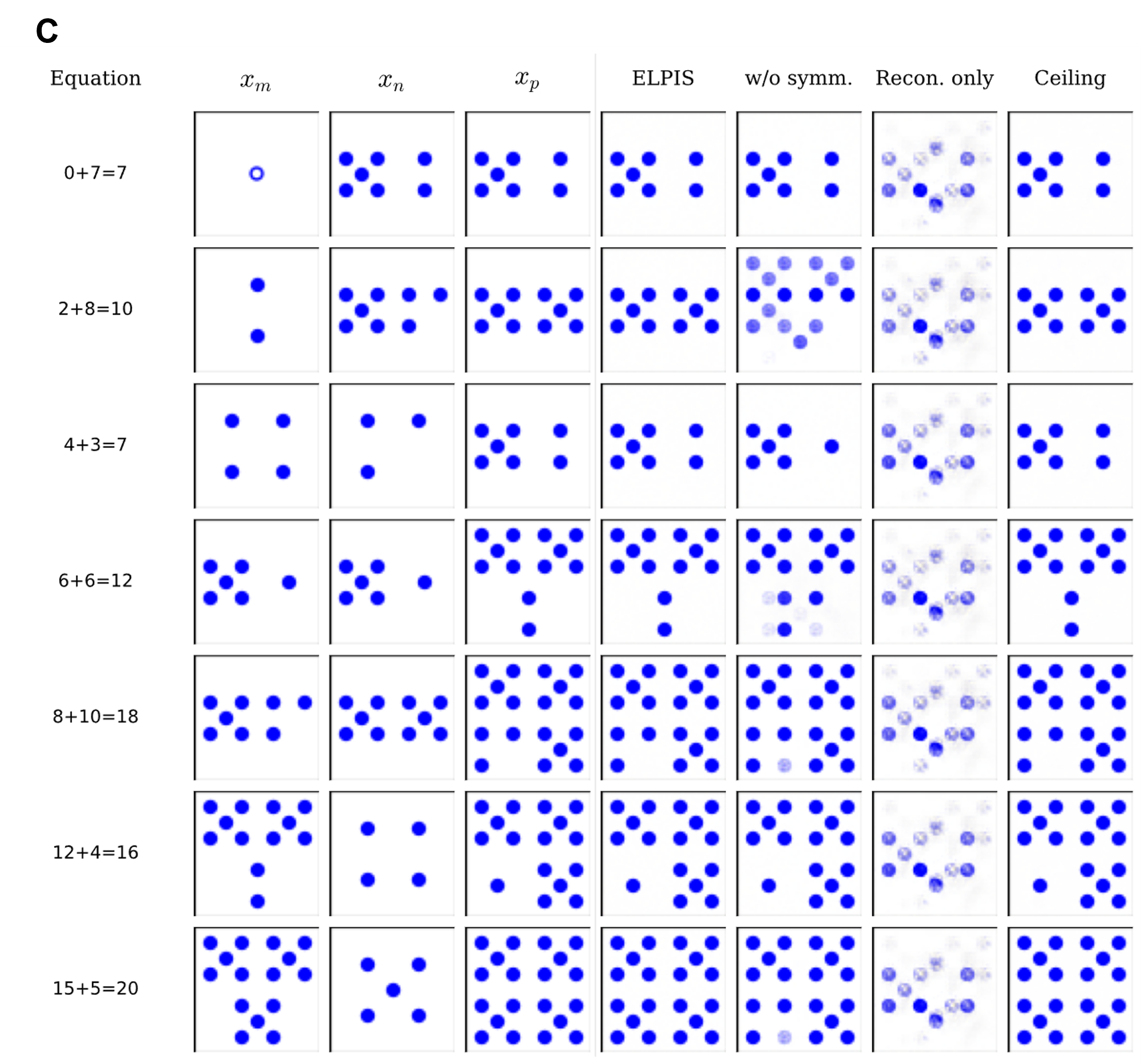}
\caption{\textbf{Blue-dot arrays and additional results.} (\textbf{A}) Blue-dot arrays from 0 to 20. We show the complete set of deterministic dot-array templates used in the main-text blue-dot experiments. Each integer \(k \in \{0,\ldots,20\}\) corresponds to a single fixed prototype. The symbol ``0'' is rendered as a hollow circle for visual consistency. (\textbf{B}) Quantitative results of addition accuracy and interpolation accuracy using the Distance-based Matching (DM) criterion. Error bars indicate standard deviation over 20 independent runs. (\textbf{C}) Qualitative examples of generated sums on held-out test queries. The first four columns show the equation, the two addends \((x_m,x_n)\), and the ground-truth sum \(x_p\), while the last four columns show the corresponding sums generated by ELPIS and the alternative models.}
\label{fig:supp-blue-dots}
\end{figure}

\textbf{Nested subtraction runs.} Subtraction transfer introduces a
second supervised training stage on top of each frozen addition
representation. For each of the 20 independently trained addition
models, we therefore trained 20 independently initialized subtraction
heads, yielding \(20 \times 20 = 400\) subtraction evaluations.
Subtraction performance is summarized as mean \(\pm\) standard deviation
over these evaluations.

\textbf{Quantitative results.} Fig.~\ref{fig:supp-blue-dots}B shows additional quantitative results comparing the addition and interpolation accuracy of ELPIS with those of the baseline models. Unlike the main text, which uses the Hard Matching (HM) criterion, these results are evaluated using the Distance-based Matching (DM) criterion, while yielding consistent conclusions.

\textbf{Qualitative results.} Fig.~\ref{fig:supp-blue-dots}C illustrates the qualitative
examples of generated sums from ELPIS and the comparison models.

\subsection*{S.1.4. Additional Experiments on Other Visual
Patterns}\label{s.1.4.-additional-experiments-on-other-visual-patterns}

Here, we adopt a similar experimental setting but use visual patterns
different from the blue-dot arrays (Fig. 1B). Across all evaluations,
the results are consistent with those obtained for the blue-dot arrays
in the main text: ELPIS consistently outperforms the variant without
symmetry and approaches the performance ceiling achieved under full-data
training, further supporting the conclusions of the main text.

\subsubsection*{S.1.4.1. Eastern tally-mark}

\begin{figure}[!htbp]
\centering
\includegraphics[width=0.95\linewidth]{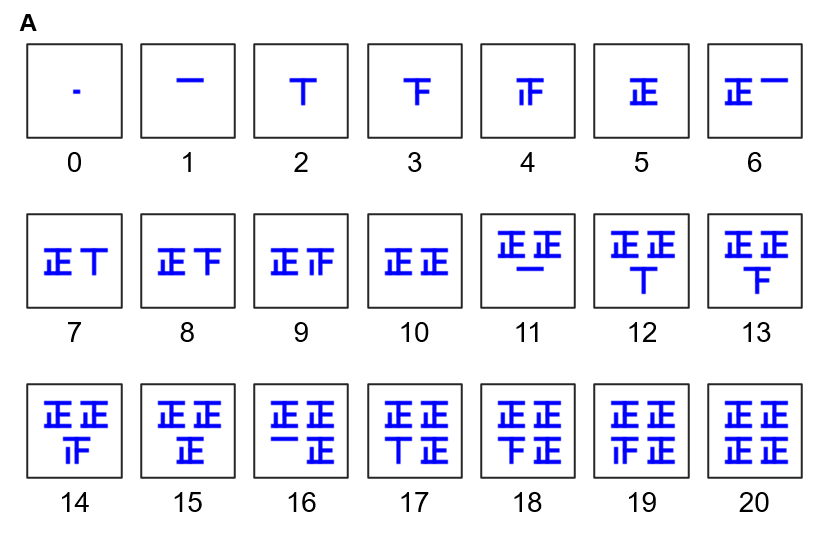}
\par\smallskip
\includegraphics[width=0.95\linewidth]{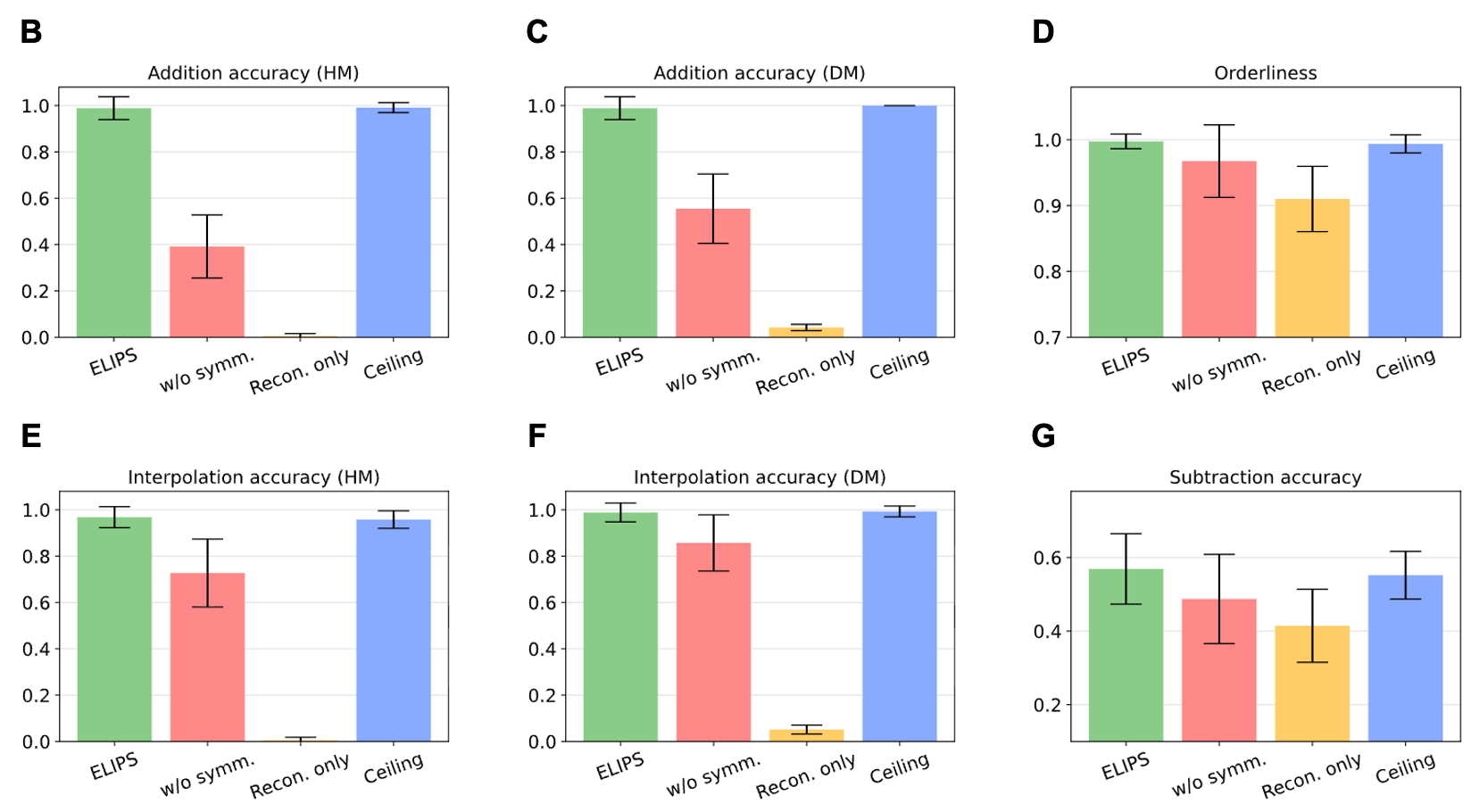}
\caption{\textbf{Eastern tally marks and experimental results.} (\textbf{A}) The visualization of Eastern tally marks for numbers from 0 to 20. (\textbf{B}) Addition accuracy using Hard Matching (HM) criterion. (\textbf{C}) Addition accuracy using Distance-based Matching (DM) criterion. (\textbf{D}) Orderliness. (\textbf{E}) Interpolation accuracy using Hard Matching (HM) criterion. (\textbf{F}) Interpolation accuracy using Distance-based Matching (DM) criterion. (\textbf{G}) Subtraction accuracy. Error bars indicate standard deviation over 20 independent runs.}
\label{fig:supp-eastern-tally-results}
\end{figure}

\begin{figure}[!htbp]
\centering
\includegraphics[width=0.95\linewidth]{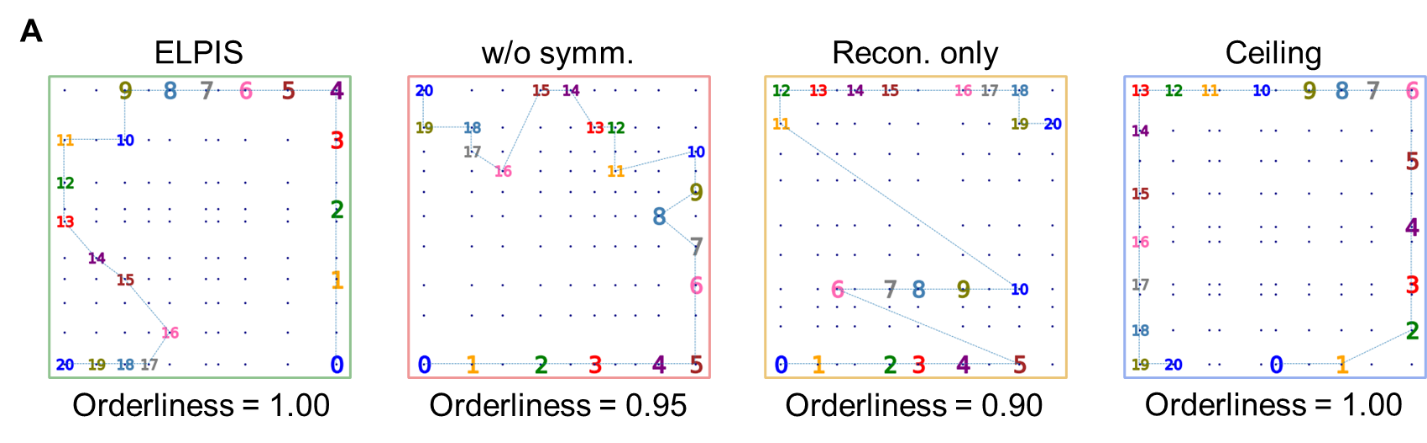}
\par\smallskip
\includegraphics[width=0.95\linewidth]{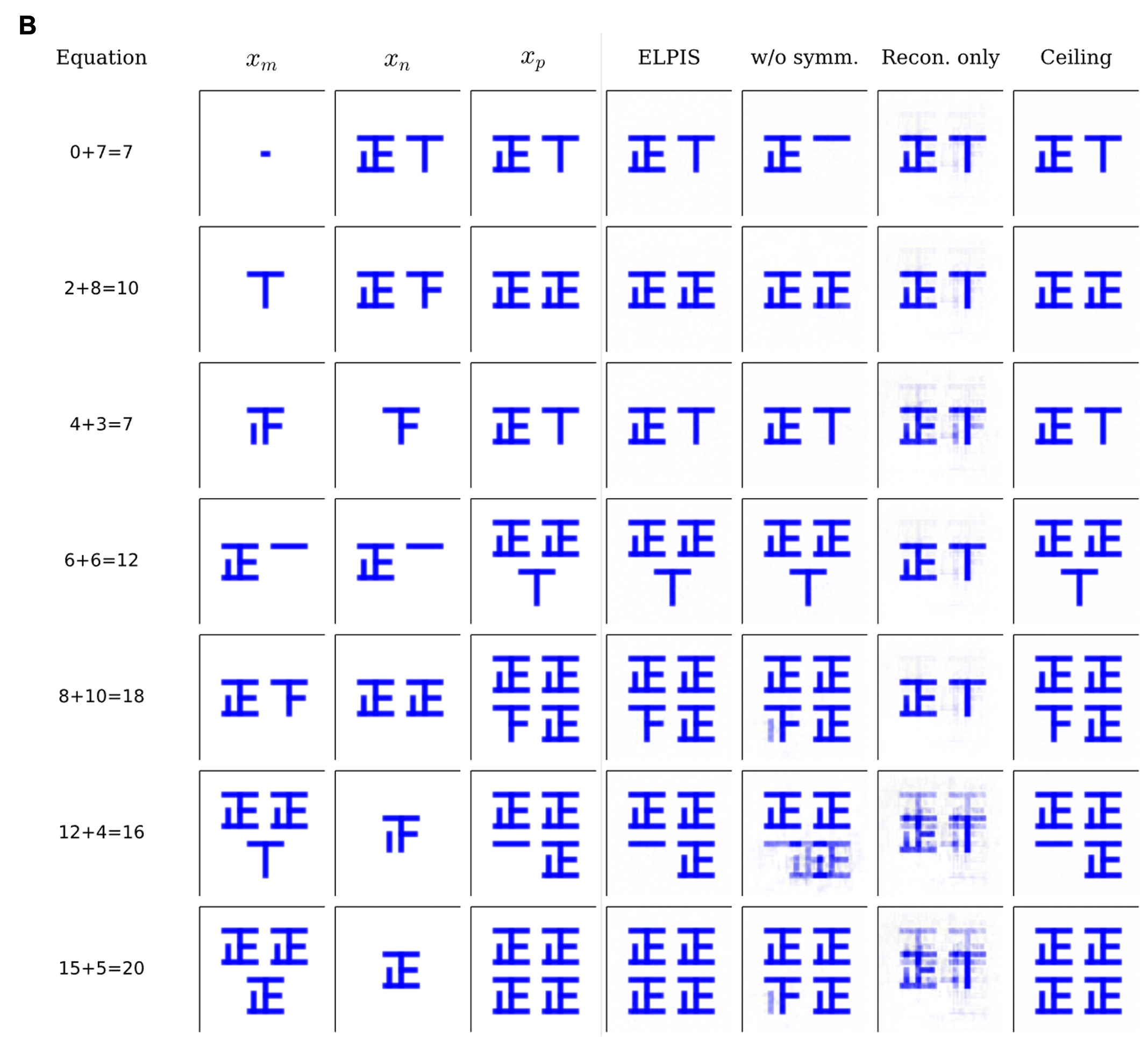}
\caption{\textbf{Qualitative results on Eastern tally marks of ELPIS and alternative models.} (\textbf{A}) Visualization of the learned latent codes. In each panel, small dots indicate all available codes in the dictionary, and colored Arabic numerals from 0 to 20 indicate the 21 number concepts that the model aims to learn. The positions of the Arabic numerals mark the used codes encoded from different numerical prototypes after training. The used codes are connected by blue lines following the order of the number concepts they encode, illustrating the orderliness of the spatial arrangement of the learned codes. (\textbf{B}) Qualitative examples of generated sums on held-out test queries. The first four columns show the equation, the two addends \((x_m,x_n)\), and the ground-truth sum \(x_p\), while the last four columns show the corresponding sums generated by ELPIS and the comparison models.}
\label{fig:supp-eastern-tally-qualitative}
\end{figure}

To simulate a slightly more structured perceptual scenario, we construct
an additional dataset using the tally-mark counting system used in many
eastern countries. In this system, the number is represented by
progressively writing the five strokes of the character ``zheng'', where a
complete character corresponds to five, and larger numbers are formed by
combining multiple complete characters with partial strokes for the
remainder. This introduces a stronger internal grouping structure
compared to dot arrays while preserving exact count information. As in
the blue-dot experiments in the main text, each number concept from 0 to
20 corresponds to a unique visual prototype and thus to a unique encoded
representation. The only change lies in the perceptual format used to
express the numbers. For evaluation, we use the same metrics as those in
the main text for the blue dots array. Quantitative results and
qualitative results are shown in Fig.~\ref{fig:supp-eastern-tally-results} and Fig.~\ref{fig:supp-eastern-tally-qualitative}, respectively.

\subsubsection*{S.1.4.2. Western tally-mark}

\begin{figure}[!htbp]
\centering
\includegraphics[width=0.8075\linewidth]{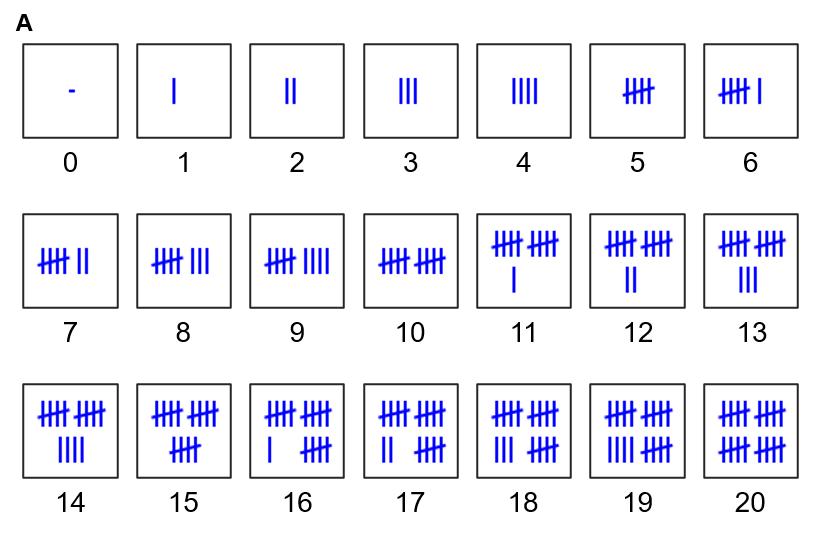}
\par\smallskip
\includegraphics[width=0.95\linewidth]{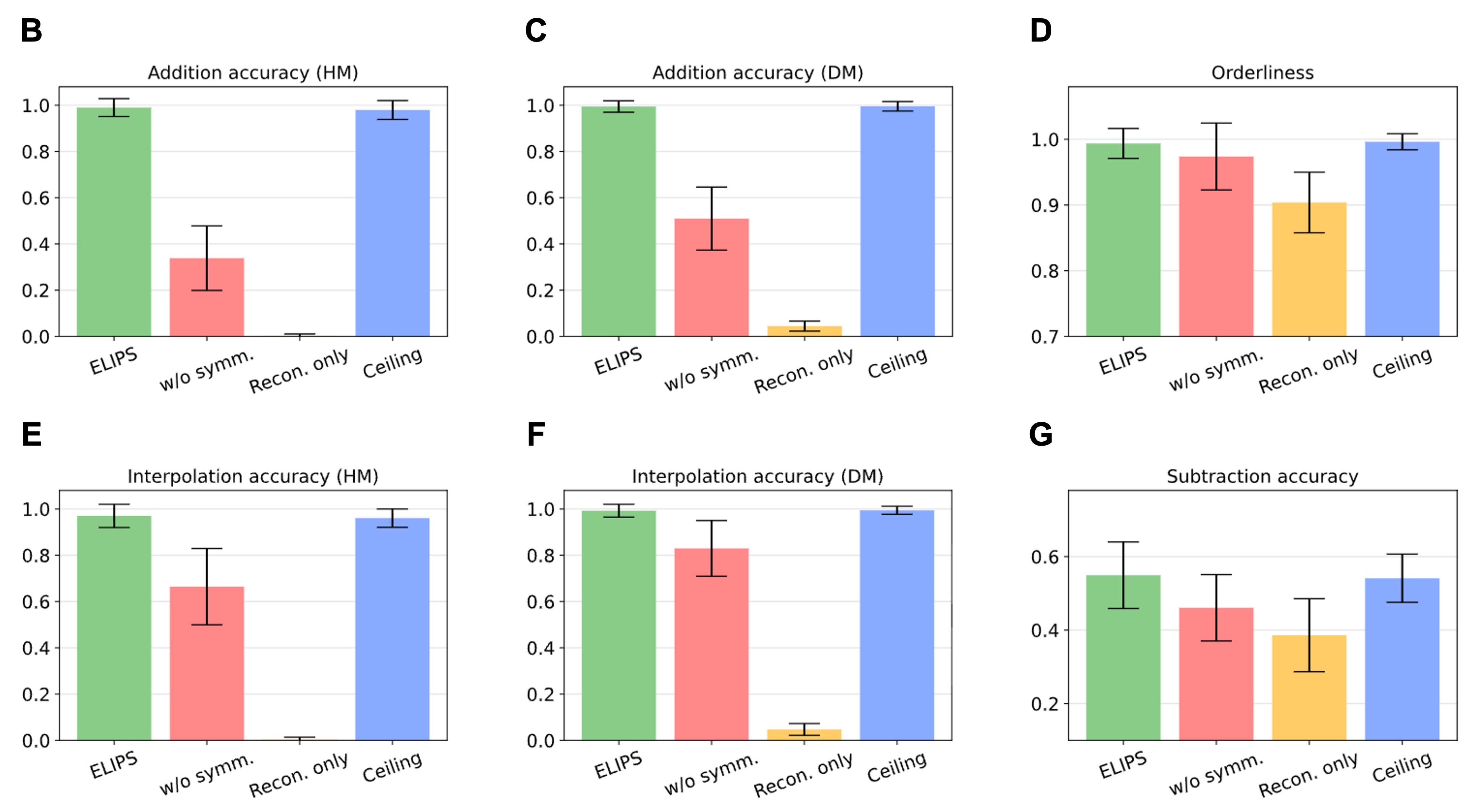}
\caption{\textbf{Western tally marks and experimental results.} (\textbf{A}) The visualization of Western tally marks for numbers from 0 to 20. (\textbf{B}) Addition accuracy using Hard Matching (HM) criterion. (\textbf{C}) Addition accuracy using Distance-based Matching (DM) criterion. (\textbf{D}) Orderliness. (\textbf{E}) Interpolation accuracy using Hard Matching (HM) criterion. (\textbf{F}) Interpolation accuracy using Distance-based Matching (DM) criterion. (\textbf{G}) Subtraction accuracy. Error bars indicate standard deviation over 20 independent runs.}
\label{fig:supp-western-tally-results}
\end{figure}

\begin{figure}[!htbp]
\centering
\includegraphics[width=0.95\linewidth]{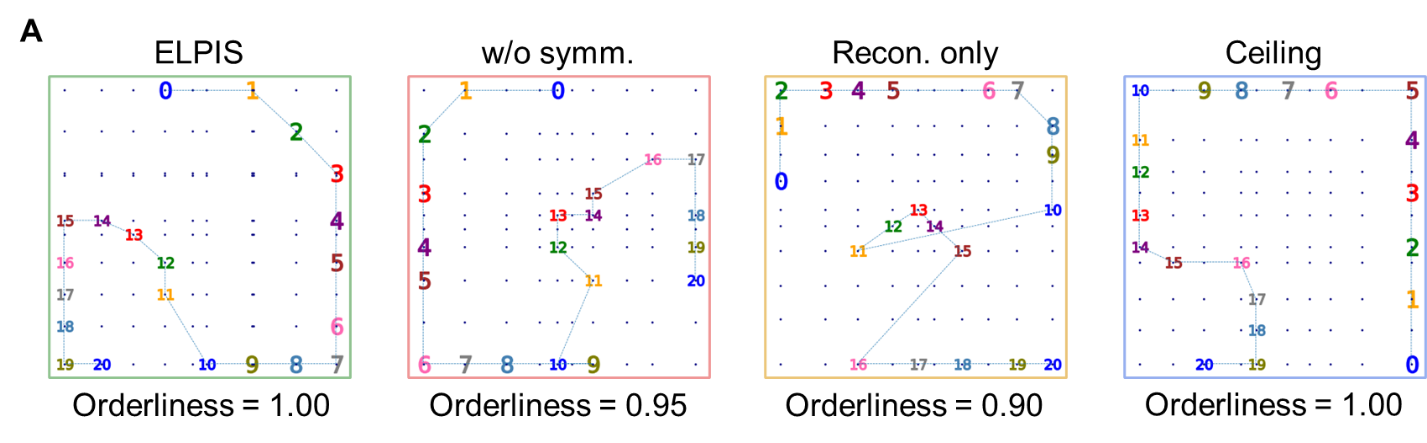}
\par\smallskip
\includegraphics[width=0.95\linewidth]{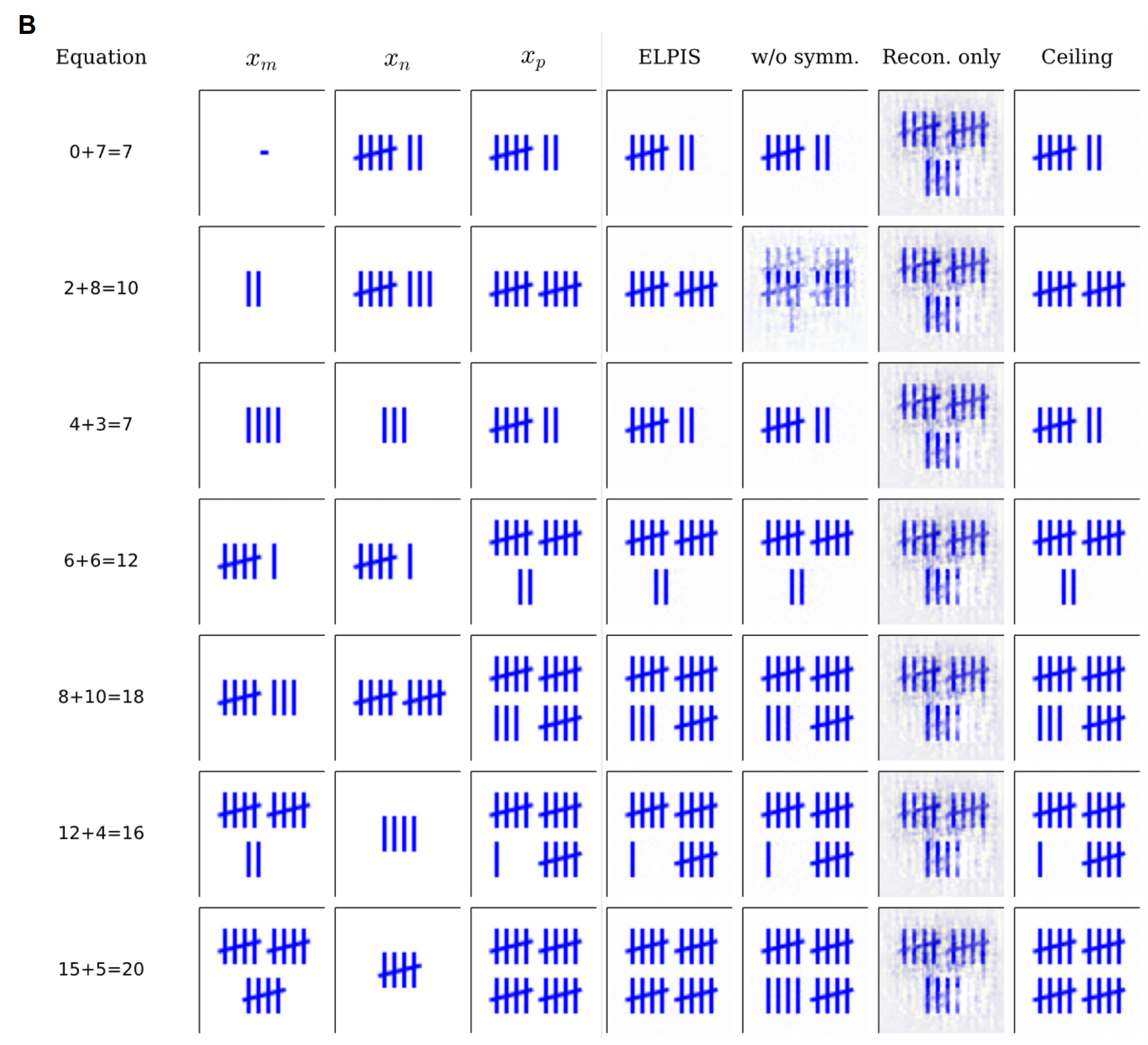}
\caption{\textbf{Qualitative results on Western tally marks of ELPIS and alternative models.} (\textbf{A}) Visualization of the learned latent codes. In each panel, small dots indicate all available codes in the dictionary, and colored Arabic numerals from 0 to 20 indicate the 21 number concepts that the model aims to learn. The positions of the Arabic numerals mark the used codes encoded from different numerical prototypes after training. The used codes are connected by blue lines following the order of the number concepts they encode, illustrating the orderliness of the spatial arrangement of the learned codes. (\textbf{B}) Qualitative examples of generated sums on held-out test queries. The first four columns show the equation, the two addends \((x_m,x_n)\), and the ground-truth sum \(x_p\), while the last four columns show the corresponding sums generated by ELPIS and the comparison models.}
\label{fig:supp-western-tally-qualitative}
\end{figure}

We further construct a variant using the tally-mark system popular in many Western countries, in which a number is represented by sequential strokes grouped in units of five (four vertical strokes followed by a diagonal crossing stroke). Larger numbers are formed by repeating such five-stroke units and adding the remaining strokes. This experiment is otherwise identical to the Eastern tally-mark setting. Quantitative results and qualitative results are shown in Fig.~\ref{fig:supp-western-tally-results} and Fig.~\ref{fig:supp-western-tally-qualitative}, respectively.

\subsubsection*{S.1.4.3. Random Blurred Dots}

\begin{figure}[!htbp]
\centering
\includegraphics[width=0.8075\linewidth]{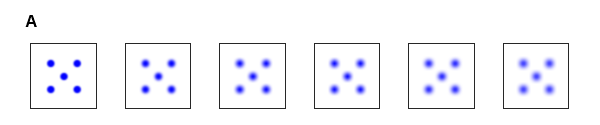}
\par\smallskip
\includegraphics[width=0.95\linewidth]{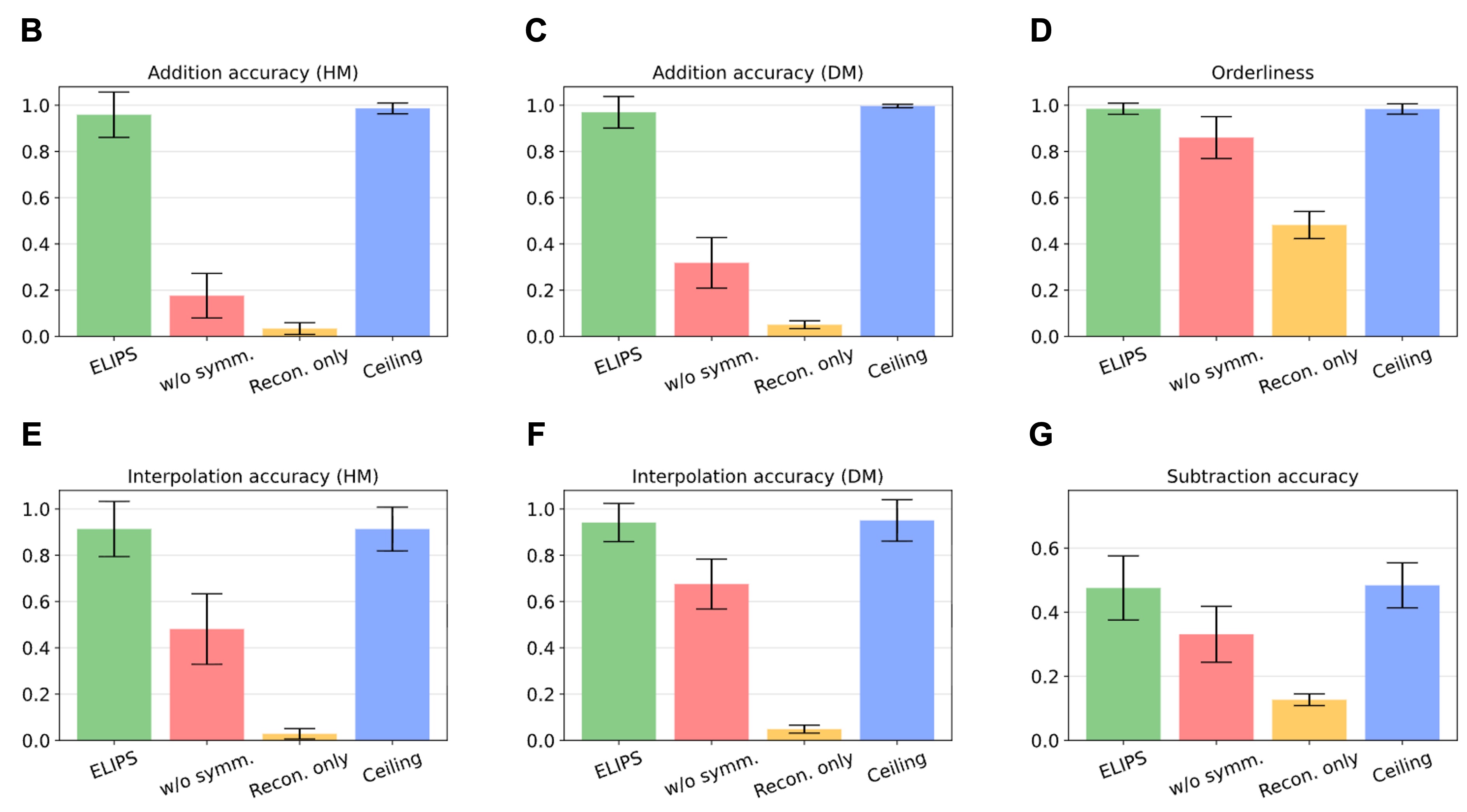}
\caption{\textbf{Random blurred blue-dot arrays and experimental results.} (\textbf{A}) Visualization of randomly blurred blue-dot arrays. For each image, a Gaussian blur is applied with kernel size sampled from \((5,7,9)\) and standard deviation \(\sigma \sim \mathcal{U}(0.5,3.0)\). Only examples for five objects are shown; other numbers follow the same stochastic rendering procedure. (\textbf{B}) Addition accuracy under the Hard Matching (HM) criterion. (\textbf{C}) Addition accuracy under the Distance-based Matching (DM) criterion. (\textbf{D}) Orderliness of learned symbolic representations. (\textbf{E}) Interpolation accuracy under the Hard Matching (HM) criterion. (\textbf{F}) Interpolation accuracy under the Distance-based Matching (DM) criterion. (\textbf{G}) Subtraction accuracy as a downstream evaluation. Error bars indicate standard deviation over 20 independent runs.}
\label{fig:supp-blurred-results}
\end{figure}

\begin{figure}[!htbp]
\centering
\includegraphics[width=0.85\linewidth]{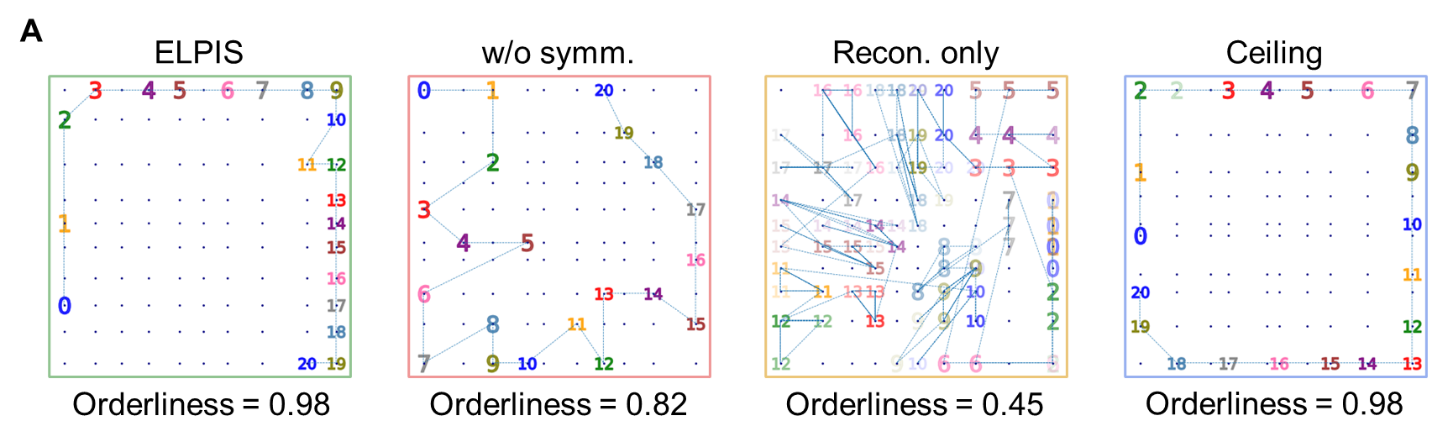}
\par\smallskip
\includegraphics[width=0.85\linewidth]{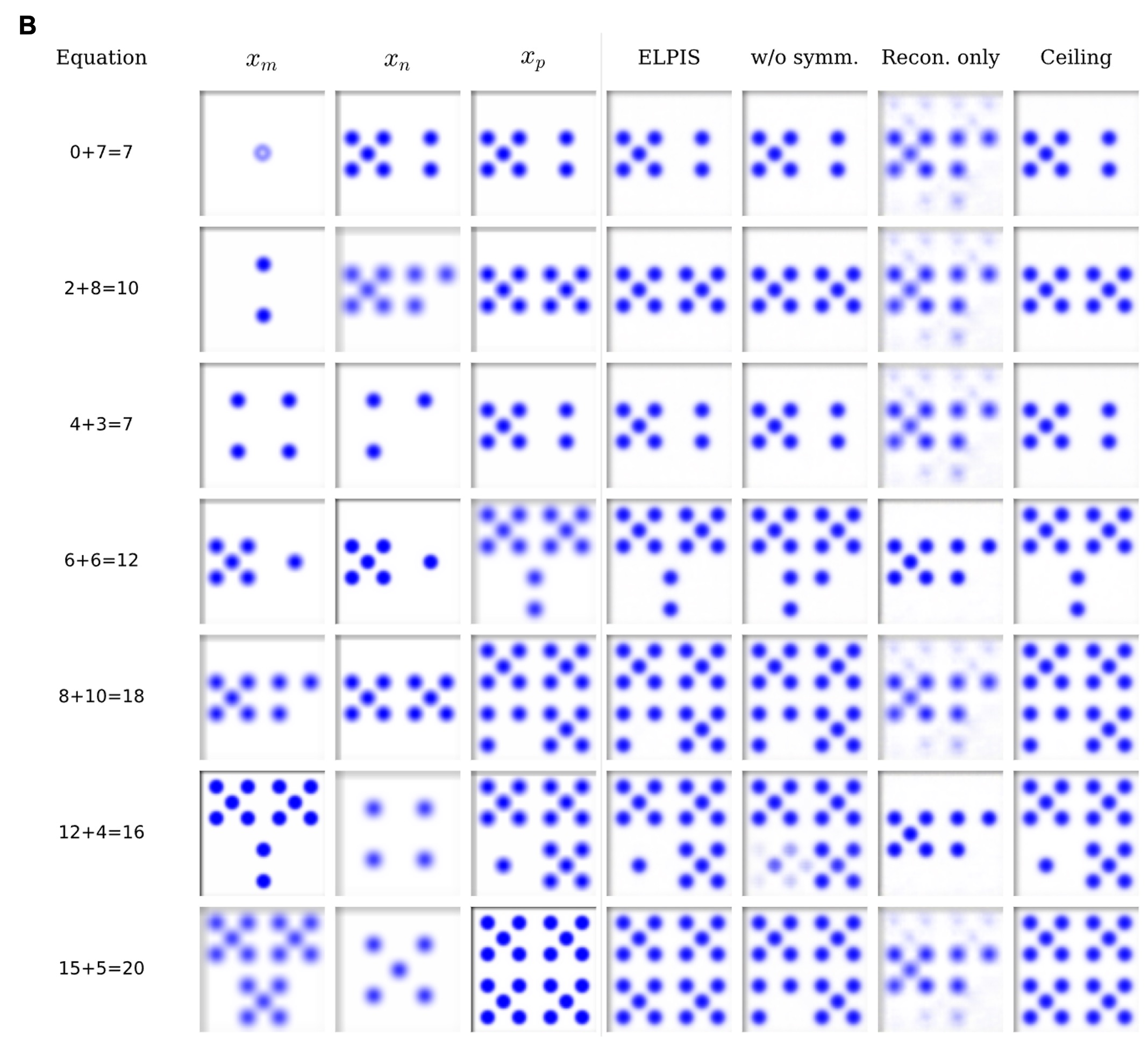}
\caption{\textbf{Qualitative results on Random blurred blue-dot arrays of ELPIS and alternative models.} (\textbf{A}) Visualization of the learned latent codes. In each panel, small dots indicate all available codes in the dictionary, and colored Arabic numerals from 0 to 20 indicate the number concepts that the model aims to learn. The positions of the Arabic numerals mark the used codes encoded from different numerical prototypes after training. The used codes are connected by blue lines following the order of the number concepts they encode, illustrating the orderliness of the spatial arrangement of the learned codes. The color intensity of each numeral indicates the proportion of prototypes assigned to that code, ranging from faint to fully saturated, since in this setting, a number concept may correspond to multiple prototypes. (\textbf{B}) Qualitative examples of generated sums on held-out test queries. The first four columns show the equation, the two addends \((x_m,x_n)\), and the ground-truth sum \(x_p\), while the last four columns show the corresponding sums generated by ELPIS and the comparison models.}
\label{fig:supp-blurred-qualitative}
\end{figure}

To examine whether ELPIS relies on exact pixel-level spatial templates
or truly abstracts number concepts from perceptual inputs, we introduce
a blurred variant of the blue-dot dataset mentioned in the main text. In
this setting, each dot-array image is randomly perturbed by Gaussian
blur during both training and testing. Specifically, for every image in
a triplet, we apply a GaussianBlur transform implemented in TorchVision
\cite{torchvision2016} with the kernel size randomly sampled from \((5,7,9)\), and
standard deviation \(\sigma\) uniformly sampled from the interval
\((0.5,\ 3.0)\). As a result, each number concept corresponds to
infinitely many perceptual realizations with varying levels of
smoothness and local distortion. Unlike the deterministic blue-dot
setting in the main text, this blurred variant falls into a
multiple-visual-realization setting: each number concept no longer
corresponds to a unique prototype image, but to a stochastic
distribution of perceptual instances generated on-the-fly. Importantly,
the underlying dot configurations remain unchanged; only the visual
sharpness and local contrast are altered. The training and test splits
over ordered addend pairs remain identical to those shown in Table~\ref{tab:addition-split}.
Blur is applied independently to all images in every triplet, including
both addends and sums. Thus, there is no distributional shift between
training and evaluation in terms of blur statistics. Quantitative
results and qualitative results are shown in Fig.~\ref{fig:supp-blurred-results} and Fig.~\ref{fig:supp-blurred-qualitative},
respectively.

\textbf{Evaluation protocol under multiple visual realizations.} We
evaluate all metrics using the same general framework defined in Methods,
but adapt each metric to handle settings in which the same number
concept can be represented by multiple visual realizations. In such
settings, a single integer label (number concept) is no longer
associated with a unique input image or a unique encoded code. For
example, random blur can produce different visual realizations of the
same underlying dot pattern, which may then be encoded into distinct
latent codes or embeddings. As a result, a single integer label may
correspond to a set of latent codes/embeddings rather than a unique
code. We therefore introduce the following metric-specific
modifications. In the reported multiple-realization experiments, each
evaluation query is evaluated over 16 visual realizations: independently
sampled renderings for random blur, or the 16 fixed shape--color variants
for multi-style dots.

\textbf{Addition accuracy (Hard Matching).} In the
multiple-visual-realization setting, each evaluation query
\((m+n=p)\) in the test set is evaluated over these 16 visual
realizations. Hard Matching
is no longer performed directly at the code level. Instead of requiring
the predicted code \(e_{m \oplus n}\) to exactly match the encoded
target code \(e_p\), we compare their associated integer
labels. To determine the label associated with each code, we first
encode all images in the test set into latent codes. For each code, we
collect the integer labels of all images assigned to that code and map
the code to the most frequent label by majority vote. A prediction is
counted as correct if the label assigned to
\(e_{m \oplus n}\) equals the ground-truth sum \(p\).

\textbf{Addition accuracy (Distance-based Matching).} In the
multiple-visual-realization setting, each evaluation query
\((m+n=p)\) in the test set is evaluated over these 16 visual
realizations.
Distance-based Matching also evaluates addition as a 21-way
nearest-candidate matching problem over integer labels \(0,\ldots,20\).
For each test query \(m + n = p\), we first obtain the predicted sum
code \(e_{m \oplus n}\). We then encode the visual prototypes of all
integer labels into discrete codes and use them as candidate answers.
Since each integer has multiple visual realizations in this setting, the
correct candidate is the encoded code of the ground-truth sum prototype
for label \(p\), while for each incorrect label \(k \neq p\), we
randomly sample one prototype from the test-set images of label \(k\)
and use its encoded code as a distractor candidate. This yields one
correct candidate and 20 distractor candidates. The prediction is
counted as correct if \(e_{m \oplus n}\) is closest, under
Euclidean distance, to the candidate code associated with the
ground-truth label \(p\). To reduce the variance introduced by
distractor sampling, we repeat this procedure for multiple trials, 10 by
default, and report the mean accuracy across trials.

\textbf{Interpolation accuracy (Hard Matching / Distance-based
Matching).} In the multiple-visual-realization setting, each integer
label may correspond to multiple encoded codes. Therefore, for each
integer label \(k \in \{0,\ldots,20\}\), we maintain a
pool of encoded codes collected from all evaluation images with label
\(k\). Interpolation queries are constructed following the same
principle as in the main text, but midpoint codes are now formed by
sampling from these label-specific pools. Specifically, to construct a
midpoint code between neighboring integers \(k\) and \(k + 1\), we
randomly sample one code from the pool of label \(k\) and one code from
the pool of label \(k + 1\), and take their average. To obtain more
reliable statistics, each interpolation query is evaluated over 16
independently sampled midpoint realizations. We then evaluate the
resulting interpolated predictions using the two adapted criteria
described above: For Hard Matching, each predicted code is first
converted to its majority-vote integer label before comparison with the
ground-truth label. For Distance-based Matching, each predicted code is
compared against a sampled candidate set containing one code per label,
and the final accuracy is averaged over repeated sampling trials.

\textbf{Orderliness.} In the multiple-visual-realization setting,
orderliness cannot be computed from a unique sequence of integer codes,
because each integer label may correspond to multiple encoded codes. We
therefore use the same label-specific code pools described above: for
each trial, we construct an ordered set of \(21\) codes by randomly
sampling one code from each label pool, with one sampled code for each
integer label \(k \in \{0,\ldots,20\}\). We then compute
orderliness on this sampled ordered set. To reduce the variance
introduced by code sampling, we repeat this procedure for multiple
trials (10 by default) and report the average orderliness across trials.

\textbf{Subtraction (downstream evaluation).} We keep the subtraction
evaluation procedure unchanged: the encoder and codebook learned from
addition are frozen, and a lightweight subtraction head is trained on
the subtraction training pairs and evaluated on held-out pairs. The only
modification in the multiple-visual-realization setting is that each
subtraction evaluation query is evaluated over 16 different visual
realizations. The reported subtraction accuracy is averaged over these
realizations.

Across all evaluation metrics---including addition accuracy,
interpolation accuracy, orderliness, and subtraction accuracy---ELPIS
consistently outperforms the model without intrinsic symmetry and
approaches the ceiling performance obtained under full-data training.
These results indicate that the learned symbolic representations are
robust to stochastic perceptual perturbations and are not tied to
precise pixel-level templates.

\subsubsection*{S.1.4.4. Multi-style Dots}

\begin{figure}[!htbp]
\centering
\includegraphics[width=0.855\linewidth]{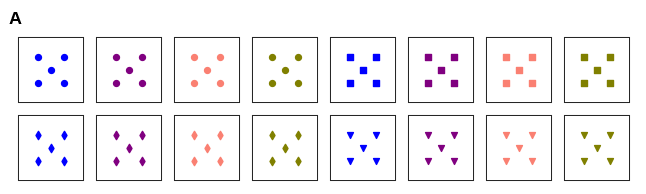}
\par\smallskip
\includegraphics[width=0.95\linewidth]{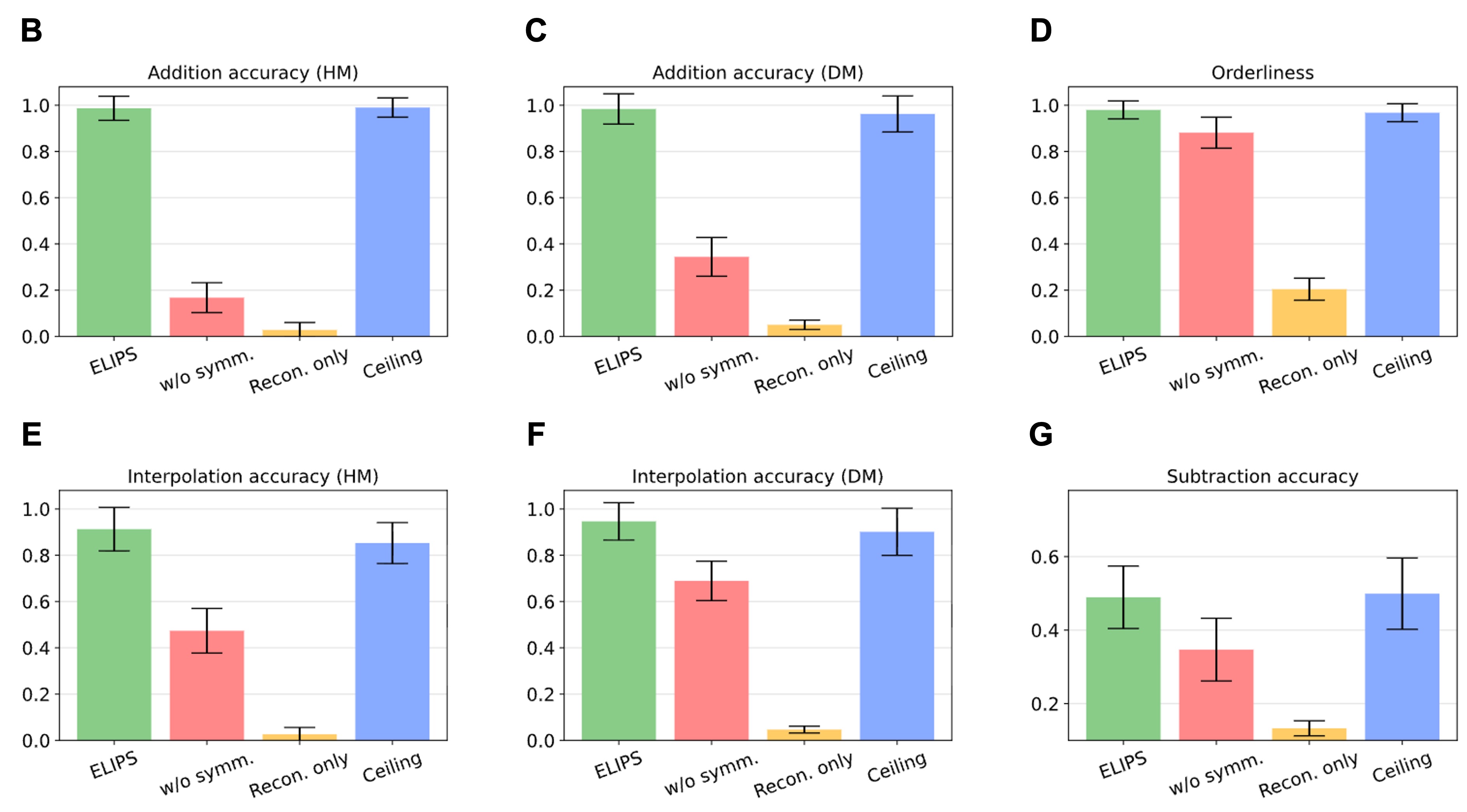}
\caption{\textbf{Multi-style dots and experimental results.} (\textbf{A}) The visualization of 16 kinds of multi-style dots for numbers, only patterns for five objects are shown here; other numbers follow a similar idea. (\textbf{B}) Addition accuracy using Hard Matching (HM) criterion. (\textbf{C}) Addition accuracy using Distance-based Matching (DM) criterion. (\textbf{D}) Orderliness. (\textbf{E}) Interpolation accuracy using Hard Matching (HM) criterion. (\textbf{F}) Interpolation accuracy using Distance-based Matching (DM) criterion. (\textbf{G}) Subtraction accuracy. Error bars indicate standard deviation over 20 independent runs.}
\label{fig:supp-multistyle-results}
\end{figure}

\begin{figure}[!htbp]
\centering
\includegraphics[width=0.85\linewidth]{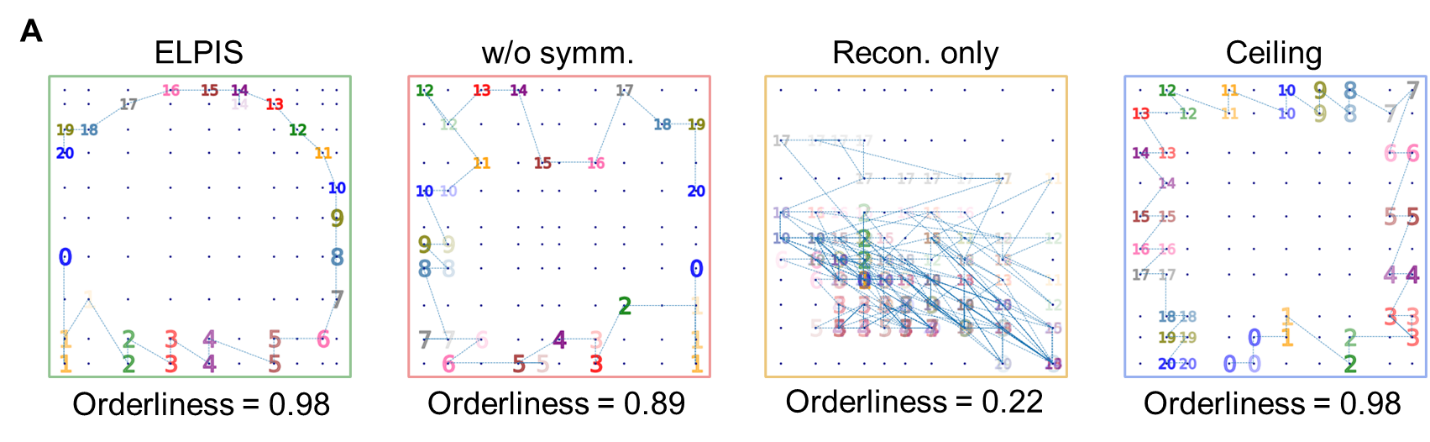}
\par\smallskip
\includegraphics[width=0.85\linewidth]{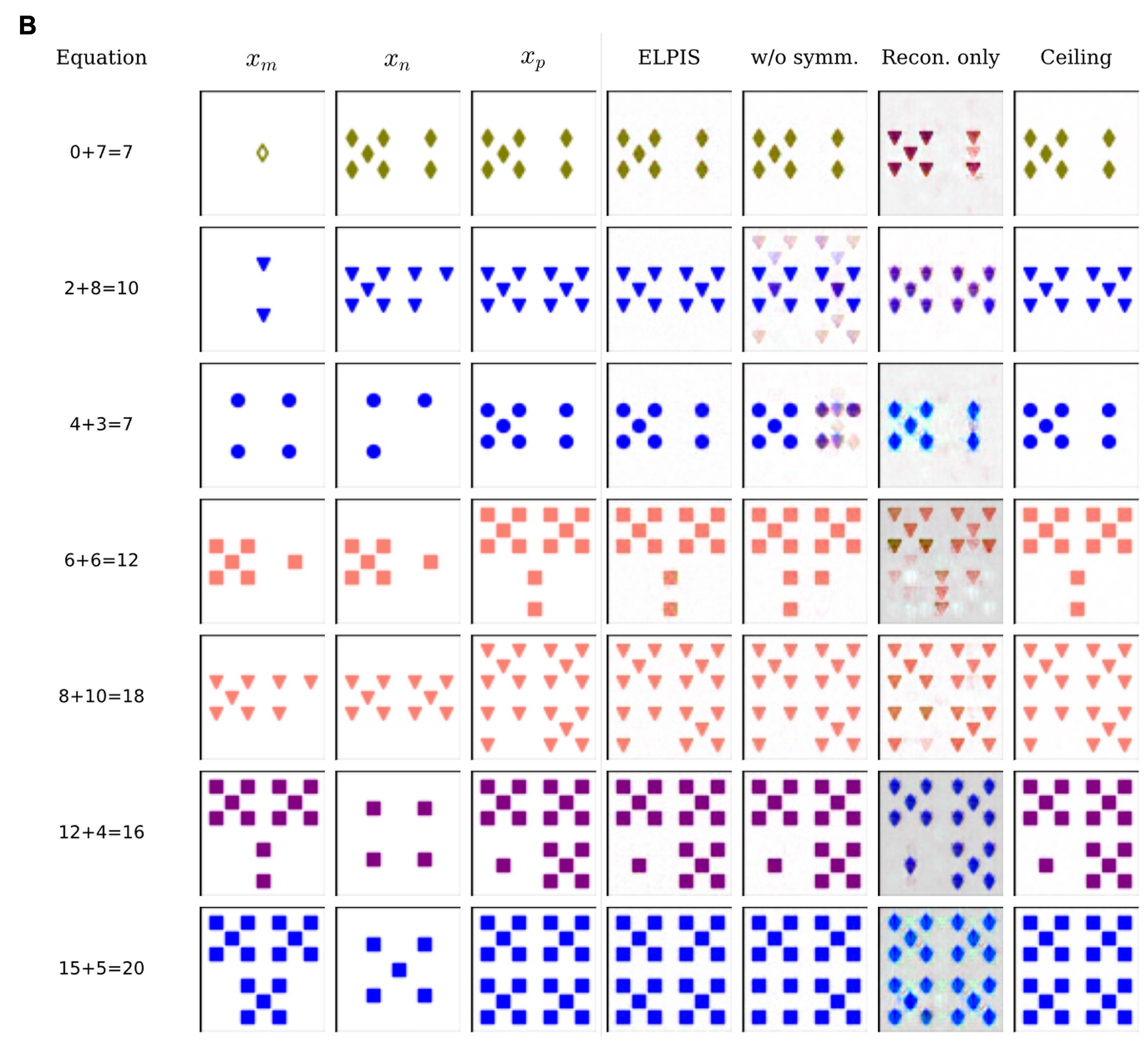}
\caption{\textbf{Qualitative results on Multi-style dots of ELPIS and alternative models.} (\textbf{A}) Visualization of the learned latent codes. In each panel, small dots indicate all available codes in the dictionary, and colored Arabic numerals from 0 to 20 indicate the 21 number concepts that the model aims to learn. The positions of the Arabic numerals mark the used codes encoded from different numerical prototypes after training. The used codes are connected by blue lines following the order of the number concepts they encode, illustrating the orderliness of the spatial arrangement of the learned codes. The color intensity of each numeral indicates the proportion of prototypes assigned to that code, ranging from faint to fully saturated, since in this setting, a number concept may correspond to multiple prototypes. (\textbf{B}) Qualitative examples of generated sums on held-out test queries. The first four columns show the equation, the two addends \((x_m,x_n)\), and the ground-truth sum \(x_p\), while the last four columns show the corresponding sums generated by ELPIS and the comparison models.}
\label{fig:supp-multistyle-qualitative}
\end{figure}

This experiment falls into a multiple-visual-realization setting, where each number concept is associated with 16 distinct style variants generated from four colors and four shapes (Fig.~\ref{fig:supp-multistyle-results}). Each triplet \((x_m,x_n,x_p)\) corresponds to the relation \(m+n=p\), and all three images within a triplet share the same style configuration. To accommodate this setting, we introduce a minor architectural modification. In addition to the symbolic content code \(e_c\), which represents numerical identity, the encoder outputs a continuous style vector \(z_s \in \mathbb{R}^{4}\). The decoder reconstructs images from the concatenated representation \(\mathrm{cat}(e_c,z_s)\). During training, when predicting the result image \(x_p\), the style code \(z_s\) is randomly sampled from either \(x_m\) or \(x_n\), ensuring that reconstruction is performed under a valid style condition. Empirical results are consistent with the conclusion in the main text: ELPIS can abstract number concepts from diverse visual appearances and perform addition on unseen addend pairs. To account for the multiple-visual-realization setting, we adopt the same adapted evaluation protocol as in the previous section (S.1.4.3). Quantitative and qualitative results are shown in Fig.~\ref{fig:supp-multistyle-results} and Fig.~\ref{fig:supp-multistyle-qualitative}, respectively.

\FloatBarrier
\subsection*{S.1.5. Comparison of Symmetry-based Regularization}
\label{s.1.5.-comparison-of-symmetry-based-regularization.}

\begin{figure}[!htbp]
\centering
\includegraphics[width=\textwidth]{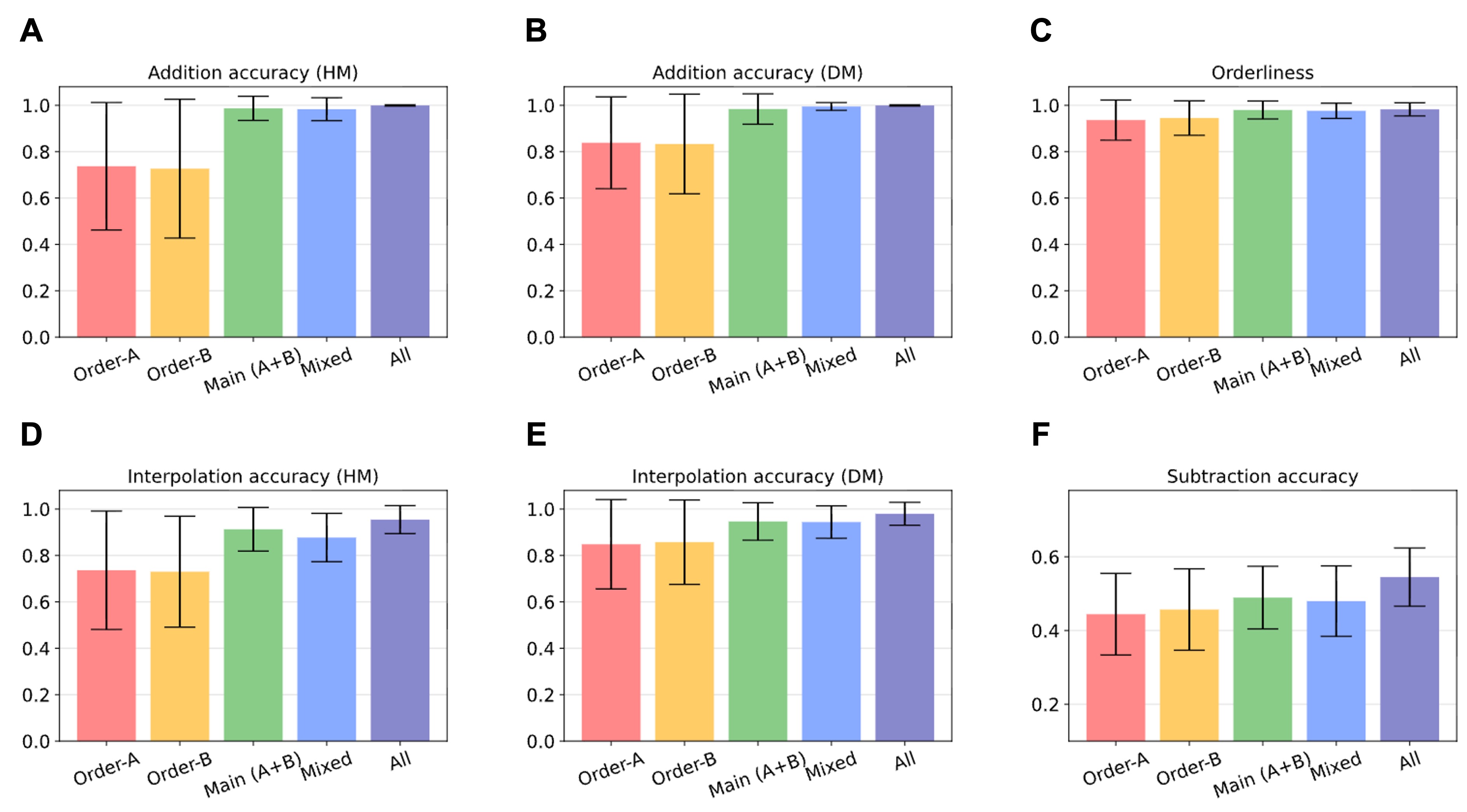}
\caption{\textbf{Comparison of evaluation metrics under different symmetry-based regularization applied to the reasoning function.} The five conditions are Order-A (Eq. \ref{eq_symm1}), Order-B (Eq. \ref{eq_symm2}), Main (A+B) (the combination of Eqs. \ref{eq_symm1} and \ref{eq_symm2} used in the main ELPIS experiments), Mixed (the mixed-order, associativity-like constraint in Eq. \ref{eq_assoc1}), and All (the combination of Eqs. \ref{eq_symm1}, \ref{eq_symm2}, and \ref{eq_assoc1}). Metrics shown include addition accuracy under (\textbf{A}) Hard Matching (HM) and (\textbf{B}) Distance-based Matching (DM), interpolation accuracy under (\textbf{D}) HM and (\textbf{E}) DM, (\textbf{C}) orderliness, and (\textbf{F}) subtraction accuracy. Error bars indicate standard deviation over 20 independent runs.}
\label{fig:supp-symmetry-ablation}
\end{figure}

The main model uses two order-preserving constraints, denoted
\textit{Order-A} and \textit{Order-B} in Fig.~\ref{fig:supp-symmetry-ablation}:
\begin{equation}
\label{eq_symm1}
h_\theta\!\left(h_\theta(a,b),c\right)
=h_\theta\!\left(h_\theta(a,c),b\right),
\end{equation}
\begin{equation}
\label{eq_symm2}
h_\theta\!\left(c,h_\theta(b,a)\right)
=h_\theta\!\left(b,h_\theta(c,a)\right).
\end{equation}
For comparison, we also evaluate the mixed-order, associativity-like
constraint denoted \textit{Mixed}:
\begin{equation}
\label{eq_assoc1}
h_\theta\!\left(c,h_\theta(a,b)\right)
=h_\theta\!\left(h_\theta(c,a),b\right).
\end{equation}
The remaining conditions are \textit{Main (A+B)}, which combines
Order-A and Order-B as in the main ELPIS experiments, and \textit{All},
which combines all three constraints. The setup follows the dot-array
experiments described in Methods and Supplementary Section~S.1.3. Hard
Matching, orderliness, and subtraction metrics follow Methods; the
complementary Distance-based metrics follow Supplementary Section~S.1.2.

As shown in Fig.~\ref{fig:supp-symmetry-ablation}, Order-A or Order-B
alone gives slightly lower performance across most metrics. Their
combination, Main (A+B), performs noticeably better and is comparable to
Mixed alone. Combining all three constraints gives the highest values
for most metrics, illustrating the incremental benefit of multiple
symmetry constraints.

\FloatBarrier
\subsection*{S.1.6. Additional Icon Examples and Run-level Results}
\label{s.1.6.-additional-experimental-details-for-generalizing-to-complex-visual-scenes}

\begin{figure}[!htbp]
\centering
\includegraphics[width=0.96\textwidth]{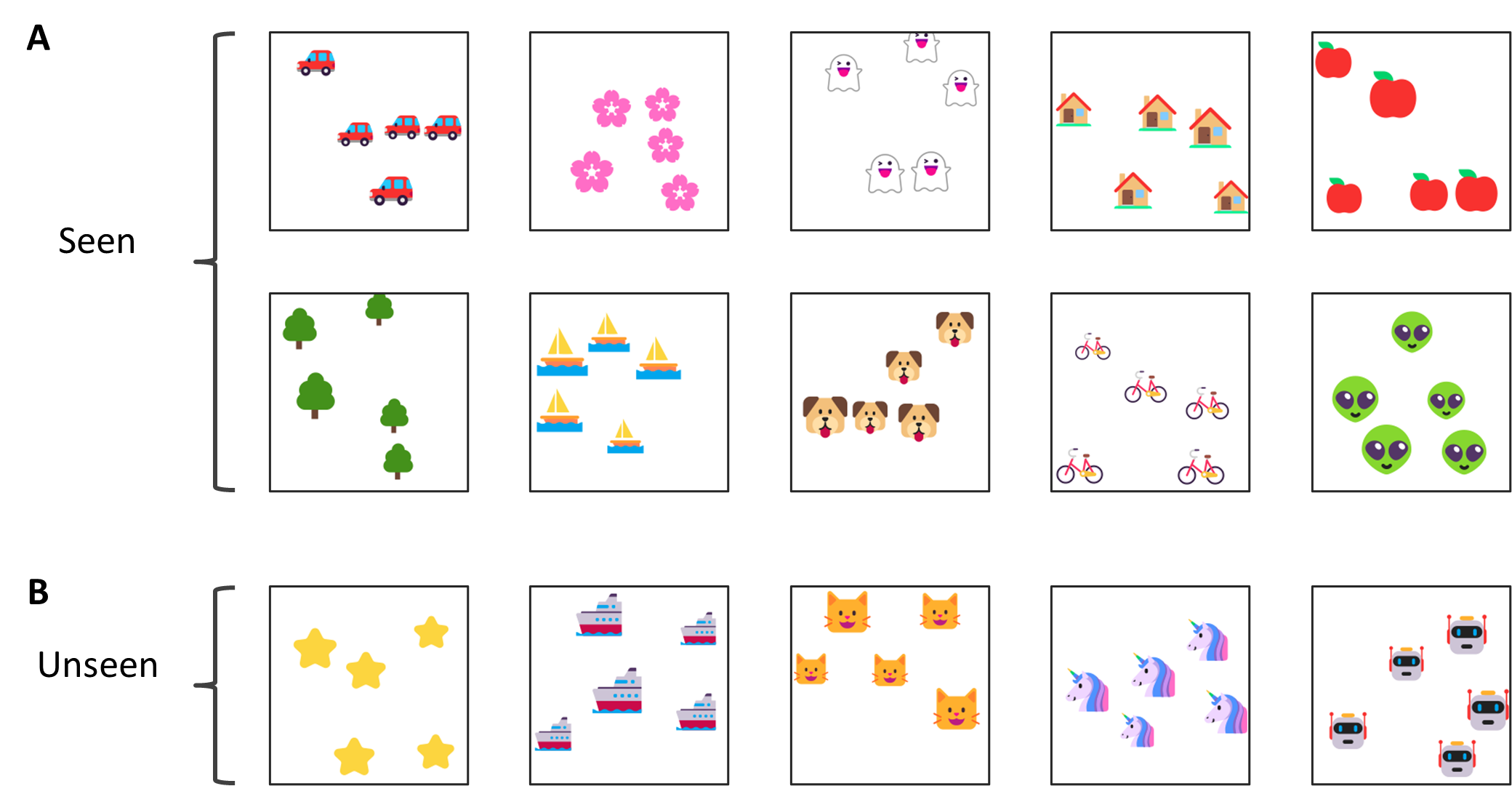}
\caption{\textbf{Seen vs. unseen icons.} We use icons from the Segoe UI Emoji font (Microsoft) as visual patterns. (\textbf{A}) The visualization of 10 seen icons used during adaptation, including cars, flowers, ghosts, houses, apples, trees, boats, dogs, bicycles, and aliens. (\textbf{B}) The visualization of 5 unseen icons used for out-of-distribution evaluation, including stars, ships, cats, unicorns, and robots. Only patterns for five objects are shown here; other numbers follow a similar idea.}
\label{fig:supp-seen-unseen-icons}
\end{figure}

The icon-adaptation architecture, objective, evaluation protocol, and
convergence criterion are defined in Methods. Figure~\ref{fig:supp-seen-unseen-icons}
shows the icon types used for the seen and unseen evaluations, and
Table~\ref{tab:icon-adaptation-runs} reports all 20 independent runs.

Of the 20 runs, 10 satisfied the training-stage convergence criterion
and were included in the main-text summary. The complete run-level
results are listed below.

\begingroup
\footnotesize
\setlength{\tabcolsep}{4pt}
\begin{longtable}{@{}rrrrl@{}}
\caption{\textbf{Perceptual icon-adaptation results for all 20 independent runs.}
Retained denotes whether the run satisfied the training-stage convergence
criterion \((\text{training accuracy} > 0.40)\) and was included in the
main-text icon-adaptation summary.}\label{tab:icon-adaptation-runs}\\
\toprule
Run & Train acc. & Seen acc. & Unseen acc. & Retained \\
\midrule
\endfirsthead
\toprule
Run & Train acc. & Seen acc. & Unseen acc. & Retained \\
\midrule
\endhead
\bottomrule
\endlastfoot
1 & 0.327 & 0.392 & 0.328 & No \\
2 & 0.978 & 0.957 & 0.574 & Yes \\
3 & 0.323 & 0.246 & 0.227 & No \\
4 & 0.982 & 0.975 & 0.676 & Yes \\
5 & 0.980 & 0.962 & 0.607 & Yes \\
6 & 0.318 & 0.408 & 0.342 & No \\
7 & 0.983 & 0.986 & 0.759 & Yes \\
8 & 0.985 & 0.982 & 0.725 & Yes \\
9 & 0.982 & 0.978 & 0.667 & Yes \\
10 & 0.346 & 0.296 & 0.309 & No \\
11 & 0.981 & 0.975 & 0.669 & Yes \\
12 & 0.366 & 0.362 & 0.397 & No \\
13 & 0.336 & 0.329 & 0.199 & No \\
14 & 0.984 & 0.956 & 0.684 & Yes \\
15 & 0.331 & 0.349 & 0.411 & No \\
16 & 0.337 & 0.345 & 0.247 & No \\
17 & 0.989 & 0.974 & 0.643 & Yes \\
18 & 0.306 & 0.243 & 0.121 & No \\
19 & 0.987 & 0.978 & 0.559 & Yes \\
20 & 0.338 & 0.349 & 0.339 & No \\
\end{longtable}
\endgroup

Across all 20 adaptation attempts, the mean accuracy was
\(0.658 \pm 0.334\) on the training set, \(0.652 \pm 0.331\) on seen
icons, and \(0.474 \pm 0.202\) on unseen icons. For the 10 retained
converged runs, the corresponding means were \(0.983 \pm 0.003\),
\(0.972 \pm 0.010\), and \(0.656 \pm 0.063\), respectively. For the 10
excluded collapsed runs, the corresponding means were
\(0.333 \pm 0.016\), \(0.332 \pm 0.055\), and \(0.292 \pm 0.092\),
respectively. Thus, the main-text icon results should be interpreted as
generalization conditional on successful perceptual adaptation, whereas
the full 20-run distribution documents the stability of the adaptation
procedure.

\FloatBarrier
\section*{S.2. ELPIS in Learning Pitches and
Scales}\label{s.2.-elpis-in-learning-pitches-and-scales}

The music model and learning objectives are described in Methods. This
section provides dataset synthesis and preprocessing, implementation and
training details, and supplementary evaluation and analysis, using the
music notation defined in Methods.

\subsection*{S.2.1. Dataset Synthesis and Preprocessing}\label{s.2.1.-dataset-description}

The dataset consists of monophonic music audio rendered from a saxophone
synthesizer playing 12 ascending major scales, restricted in a single
octave (MIDI 48 to 59). When the scale ascends beyond this range, the
pitch wraps around to the lowest note of the octave. The saxophone
timbre is chosen because it exhibits minimal exponential decay and
contains rich intra-note variations. Rendered notes are played for one
second with a random velocity between 80 and 120, and further
diversified with a random amplitude envelope between linear and
sinusoid. The envelope of each note starts from the ending amplitude of
the previous note and ends at an amplitude scaled by a random factor
between 0.8 and 1.2. We loop the scales until there are 90 notes in
total for longer sequences. During training, we iteratively generate
such dataset. During validation and testing, we generate 100 such
sequences for each major scale. In the experiment where 3 keys are seen,
C, E and G\# are used for training and validation, while others are held
out for testing. In the experiment where 6 keys are seen, C, G, D, A, E
and B are used for training and validation, with the others held out for
testing.

All audio files are synthesized at a sample rate of 16kHz. The audio
files are then normalized and processed to magnitude mel-spectrograms.
Concretely, we use a short-time Fourier transform with an FFT size of
1024, a window length of 1024 samples, and a hop size of 256 samples.
The resulting linear-frequency spectrogram (513 frequency bins) is then
mapped into a 128-bin representation using a MelScale transform.

\subsection*{S.2.2. Model Implementation and Training Details}\label{s.2.2.-model-and-training-details}

The encoder has two convolutional stages, each comprising residual
blocks with GELU activations and batch normalization. The first stage
has 12 residual blocks with convolutional kernels of size \((9,\ 3)\)
and downsampling with stride \((2,\ 2)\) after every three blocks.
The second stage has 6 residual blocks with kernels of size
\((5,\ 3)\) and downsampling with stride \((2,\ 1)\) after every
three blocks. The resulting feature map is flattened and linearly
projected to \(D=128\). The decoder mirrors the encoder, with a linear
projection back to a feature map and two transpose-convolutional stages
interleaved with residual transpose blocks and upsampling (scale
factors \((2,\ 1)\) then \((2,\ 2)\)). The unfolding module is a
single-layer recurrent neural network with hidden size \(D\).

For each setting, we train 5 models with different random
initializations. Each model was trained for 6000 steps with a batch size
of 256. We used the AdamW optimizer with a learning rate of
\(10^{-4}\). The learning rate was scheduled by cosine annealing every
2000 steps. All modules and training procedures were implemented in
PyTorch and trained on a single NVIDIA RTX 5000 Ada GPU. All checkpoints
are chosen based on the best validation loss throughout training.

\subsection*{S.2.3. Decoder-based Evaluation}\label{s.2.3.-evaluation}

For the primary decoder-based metric in Fig. 5B of the
main manuscript, predicted symbols are decoded to spectrograms and
classified by a separately trained pitch classifier. The classifier is
trained on input mel-spectrograms from all 12 keys. It consists of a lightweight
convolutional neural network operating on mel-spectrograms. Given an
input mel-spectrogram segment, we first deliberately discard
high-frequency bands by keeping only the lowest 64 mel bins. The network
consists of two 2D convolutional layers (32 and 64 channels) with ReLU
activation and dropout, followed by a global max-pooling operation over
time to obtain a fixed-length representation. The pooled features are
then fed into a small MLP to output logits over 12 pitch classes. The
classifier is trained on mel-spectrograms covering all 12 keys and is
used only as an evaluation proxy: after decoding predicted symbols into
spectrograms, we classify the reconstruction and count it as correct if
the predicted pitch class matches the ground-truth.

\subsection*{S.2.4. Symbolic Evaluation}\label{s.2.4.-symbolic-evaluation}

\begin{figure}[!htbp]
\centering
\includegraphics[width=\textwidth]{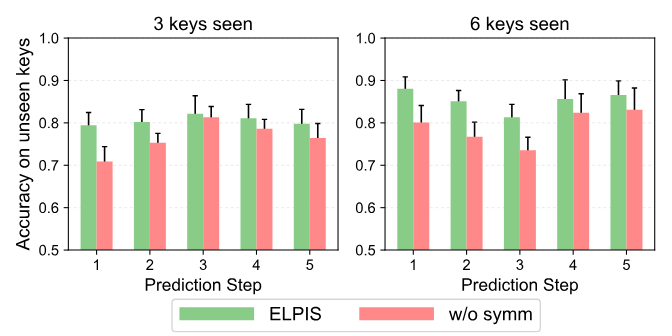}
\caption{\textbf{Comparison of future-step prediction accuracies in
learning music scales based on whether the predicted symbol is matched
to the same label as the corresponding ground truth signal.} Two setups
are shown: training and validation on (left) 3 keys or (right) 6 keys,
with the remaining keys held out for testing. All models are
well-trained and perform comparably on the validation set. Error bars denote s.d. over 5 independent runs.}
\label{fig:supp-music-prediction}
\end{figure}

We also evaluate future symbol prediction \textbf{based on the learned
symbolic representations}. For this post-hoc label-based metric, we first
match all the symbols in the codebook to ground-truth
pitch labels. Every symbol is matched to the most frequent label where
the model predicted it in the whole test set. The accuracy is computed
based on whether or not the predicted symbol is matched to the same
label as the corresponding ground truth signal.
Fig.~\ref{fig:supp-music-prediction} shows the same pattern as Fig. 5:
ELPIS still outperforms the baseline under both training settings.

\subsection*{S.2.5. Symbol--Pitch Alignment and Transition Analysis}\label{s.2.5.-transition-analysis}

\begin{figure}[!htbp]
\centering
\includegraphics[width=\textwidth]{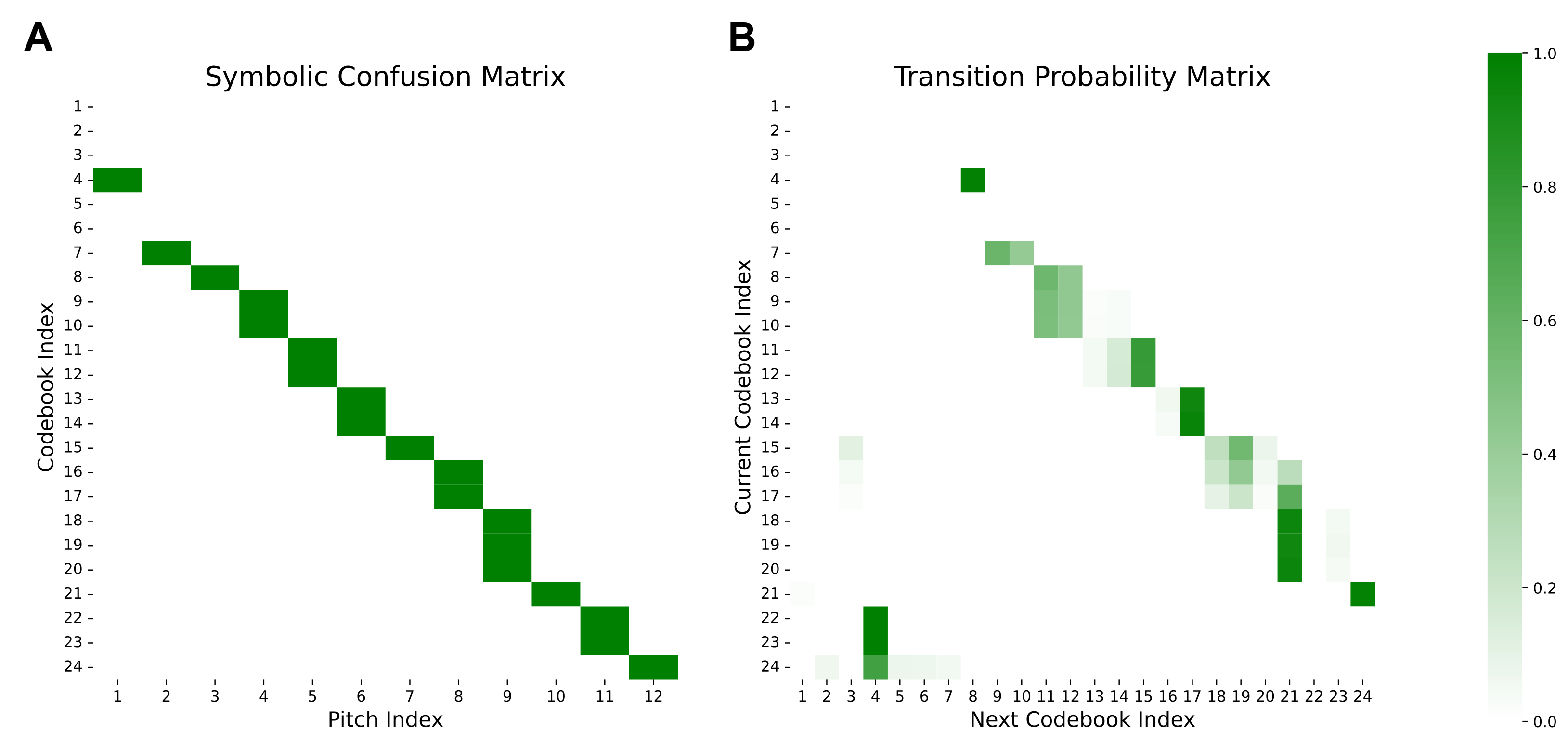}
\caption{\textbf{An example of learned pitch symbols and transposition-like
structure.} (A) Symbol-to-pitch assignment matrix of ELPIS in learning
pitches and scales. Each content codebook entry is matched to the
ground-truth pitch label that most frequently appears where that symbol
was predicted. The sparse, nearly diagonal structure indicates
that the learned content symbols are strongly aligned with discrete
pitch classes. (B) Transition probability matrix induced by the learned
local transformation module \(T\). Rows indicate the current codebook
symbol and columns indicate the predicted next codebook symbol. The
sparse banded structure, together with octave wrap-around transitions,
shows that \(T\) implements a systematic shift between pitch-related
symbols, corresponding to transposition in the learned symbolic space.}
\label{fig:supp-music-transitions}
\end{figure}

Additionally, we directly inspect whether the learned local
transformation \(T\) corresponds to a musically meaningful transposition
in the learned symbolic space. To do so, we first analyze the content
codebook learned by the audio VQ-VAE. As shown in Fig.~\ref{fig:supp-music-transitions}A, the active
symbolic codes are strongly aligned with pitch classes: each code is
assigned to one pitch label that most frequently appears where that
code was predicted, producing a near one-to-one
mapping between symbols and pitch indices. This confirms that the
discrete content symbols learned by the autoencoder primarily encode
pitch rather than low-level acoustic variations.

We then examine the transition structure induced by the learned neural
transition module \(T\). For each current codebook symbol, we apply
\(T\) and record the distribution of nearest next symbols. The resulting
transition probability matrix is shown in Fig.~\ref{fig:supp-music-transitions}B. The learned
transitions are sparse and structured: rather than mapping symbols
arbitrarily, \(T\) predominantly maps a symbol associated with one pitch
class to symbols associated with neighboring pitch classes, with
wrap-around transitions at the octave boundary. This pattern is
consistent with musical transposition in the symbolic space. In other
words, the model does not merely memorize observed scale fragments; it
learns a local operation that shifts learned pitch symbols
systematically while preserving the relational structure of the scale.
This provides a mechanistic explanation for the improved generalization
to unseen keys reported in Fig. 5B and Fig.~\ref{fig:supp-music-prediction}. Importantly, this
transposition-like structure is not imposed a priori by supervision or
domain knowledge.

\end{document}